\PassOptionsToPackage{sort&compress}{natbib}
\documentclass[twocolumn]{style}

\usepackage{amssymb}
\usepackage{xcolor}
\usepackage{tcolorbox}
\usepackage[utf8]{inputenc}
\usepackage[T1]{fontenc}
\usepackage{lmodern}
\usepackage{tcolorbox}
\usepackage{array}
\usepackage{tikz}
\usepackage{xcolor}

\definecolor{txcolor}{RGB}{27, 94, 32}   
\definecolor{rxpim}{RGB}{24, 95, 165}
\definecolor{outpim}{RGB}{127, 119, 221}
\definecolor{rxshade}{RGB}{59, 139, 212}
\definecolor{txshade}{RGB}{27, 94, 32} 

\usepackage{array}
\usepackage{makecell}
\usepackage{soul}

\usepackage{graphicx}
\usepackage{tcolorbox}
\usepackage{fontawesome5}
\usepackage{xcolor}
\usepackage{booktabs}
\usepackage{multirow}
\usepackage{algpseudocode}
\usepackage{listings}
\usepackage{enumitem}
\usepackage{caption}
\usepackage{mdframed}
\usepackage{tcolorbox}
\usepackage{algorithm}
\usepackage{algpseudocode}  
\usepackage{amsmath}        
\usepackage{tabularx}
\usepackage{algpseudocode}
\usepackage{booktabs} 
\usepackage{multirow} 
\usepackage{amsmath,amsfonts,bm}

\def\eqref#1{equation~\ref{#1}}

\def\1{\bm{1}}

\DeclareMathAlphabet{\mathsfit}{\encodingdefault}{\sfdefault}{m}{sl}
\SetMathAlphabet{\mathsfit}{bold}{\encodingdefault}{\sfdefault}{bx}{n}

\DeclareMathOperator*{\argmin}{arg\,min}

\newtcolorbox{takeawaybox}[1]{
    colback=green!5!white,
    colframe=green!50!black,
    fonttitle=\bfseries,
    title=Takeaway
}

\soulregister\cite7 \soulregister\ref7 \soulregister\eqref7 \soulregister\texttt1 \soulregister\emph1 \soulregister\textbf1
\newcommand{\best}[1]{\colorbox{txcolor!15!white}{\textbf{#1}}}
\newcommand{\secondbest}[1]{\colorbox{orange!20!white}{#1}}

\title{\LARGE Open PIM: A Benchmark for External PIM Cancellation and a Bridge Between Signal Processing and Machine Learning}

\ifdefined\affiliationlist\else
  \usepackage{authblk}
  \let\affiliation\affil
\fi

\author[1]{Gleb Karpov}
\author[2]{Svetlana Kuziakina}
\author[1]{Alexander Ryabov}
\author[1,3]{Evgeny Burnaev}
\author[1]{Egor Shvetsov}

\affiliation[1]{Applied AI Institute}
\affiliation[2]{Luxembourg Centre for Systems Biomedicine}
\affiliation[3]{AXXX}

\abstract{
Passive intermodulation (PIM) is a form of self-interference that can limit the performance of modern wireless systems. Digital PIM cancellation has been studied primarily within the signal-processing community, whereas the machine-learning community has extensively investigated a closely related problem class: learning nonlinear mappings with memory from sequential data. The two conceptually close research directions have largely evolved independently, using different terminology and lacking a widely adopted open benchmark for direct comparison. This paper aims to bridge this gap. We provide an accessible introduction to PIM cancellation for readers outside the signal-processing community and establish a common framework in which classical signal-processing model structures and neural network models can be described and compared. Using a common evaluation protocol, we compare neural network models and a polynomial Wiener--Hammerstein baseline on synthetic external-PIM data. The benchmark covers two and four transceiver channels. We find that RNN based model achieves the greatest mean cancellation on all three datasets.}

\date{\today}

\begin{document}
\maketitle

\section{Introduction}

Passive intermodulation (PIM) is a form of self-interference that arises when strong transmitted signals interact with weakly nonlinear passive structures, including components within the RF front end and metallic objects in the vicinity of the antenna. The nonlinearity mixes the transmitted carriers and produces new frequencies, some of which fall back into the receiver's band. As wireless systems move to carrier aggregation and large antenna arrays, PIM has become an increasingly important limit on performance, and cancelling it digitally has become an active area of research.

Digital PIM cancellation has been studied primarily in the signal-processing (SP) community, which has developed a rich family of model-based approaches motivated by nonlinear system identification and the physical mechanisms of PIM generation, including polynomial and Volterra-series behavioural models~\cite{11097886, lampu_cancellation_2023, lampu_air}, Wiener--Hammerstein cascade representations, and adaptive filtering~\cite{ahmmed2023overview, lampu2024thesis}. Concurrently, the machine learning (ML) community has produced a broad toolkit of data-driven sequence models (convolutional, recurrent, and attention-based) that apply naturally to the same kind of problem. At a high level, both families of methods seek to estimate a nonlinear mapping with memory from known transmit-reference signals to the observed PIM interference.

Despite this shared structure, the two bodies of work have developed in near isolation. Datasets, problem formulations, evaluation metrics, and model terminology differ substantially, which makes results difficult to compare
across studies and obscures the connections between classical and learned models. The barrier is compounded by terminology, the SP literature is written for readers already fluent in its vocabulary, which keeps the problem out of reach for many ML practitioners to whom it would otherwise be a natural fit.

Interest in applying deep learning to PIM is nonetheless
growing~\cite{li2025neuralnetworkbasedframework, yang2026complexpim}, yet to the best of our knowledge, the field lacks a widely adopted open dataset and benchmarking framework for PIM cancellation, in contrast to the adjacent digital-predistortion (DPD) setting, where open benchmarking frameworks have begun to standardise comparison~\cite{wu2024opendpd}. This leaves the field without a common ground on which classical and neural approaches can be measured against one another.

In this paper we give an accessible, jargon-light
introduction to PIM cancellation aimed at readers outside signal
processing and we place classical model structures
and neural models on common ground so they can be compared directly. In spirit
our experimental aim is close to OpenDPD~\cite{wu2024opendpd}, which benchmarks
classical and neural models for digital predistortion. For the introductory content we follow the framing and notation of the thesis~\cite{lampu2024thesis} as the most complete treatment of the field to date and a common point of reference. We also rely on the overview in~\cite{ahmmed2023overview}, which 
is self-sufficient but, like most of the literature, assumes familiarity with
SP conventions. Our introductory material therefore overlaps with these sources
by design, re-presented in general terms for a broader audience. To support
reproducible comparison, we generate synthetic external-PIM data following the
physical model~\cite{11003912}.

\paragraph{Our contributions are:} 
\begin{itemize}
  \item An accessible formulation of PIM cancellation for readers outside the
  signal-processing community, using general rather than domain-specific
  terminology;
  \item An empirical comparison of neural network models and a polynomial
  Wiener--Hammerstein baseline for PIM cancellation under a common protocol,
  together with an analysis of their computational cost;
  \item  To allow
 fair comparison for the future work we use open synthetic data based on~\cite{10758461}.
\end{itemize}
Our results show that models following the Wiener--Hammerstein structure,
in particular a recurrent core between linear filters, cancel PIM best,
while Transformer-based models are the most expensive and do not cancel PIM as effectively.

\section{Transceiver}
This section provides a brief, self-contained introduction to
transceiver and receiver systems for readers without a wireless
communications background. Only the concepts necessary for
understanding the PIM problem are covered.

A \textbf{transceiver} combines a \textbf{transmitter (TX)} and a
\textbf{receiver (RX)} co-located within the same hardware system,
allowing a base station\footnote{In cellular architectures, a base
station is the fixed physical infrastructure typically consisting of
a processing unit on the ground and an antenna array mounted on a
tower that wirelessly connects mobile user devices to the core
operator network.} to send and receive data.  TX and RX may or may not 
operate simultaneously and this depends on the duplexing scheme. In
\textbf{Frequency-Division Duplex (FDD)}, TX and RX operate
\textbf{simultaneously} on separate, non-overlapping frequency
ranges, whereas in \textbf{Time-Division Duplex (TDD)} they
alternate in time on the same frequency. FDD is the preferred choice
for many cellular deployments, as it avoids strict scheduling
overhead and timing latency. Throughout this work we consider FDD
systems.

In modern wireless architectures, both the transmitted and received
signals are processed in \textbf{IQ format}: a complex-valued
encoding in which two independent data streams are modulated onto
orthogonal sine and cosine components of the same carrier. By
exploiting this orthogonality, the system doubles the data capacity
of a single radio channel without requiring additional bandwidth.
For a more detailed explanation of IQ signals, we refer
the reader to Lyons~\cite[Ch.~8]{lyons2011understanding}.

Because TX and RX share the same hardware and operate simultaneously
in FDD, any interference between them must be resolved directly
on-device, offloading this to an external server is impossible given
real-time execution constraints. Furthermore, because modern
transceivers handle massive signal throughput, any cancellation
algorithm deployed on-device must be highly computationally efficient
and align with hardware design.

\textbf{Scaling Capacity: Multi-Carrier and Multichannel Systems.}
To support massive data throughput, transceivers scale their capacity
in two ways: \textbf{(1) Multiple Carrier Frequencies:} A single
antenna can transmit and receive on several carrier frequencies
simultaneously, each occupying its own narrow frequency range.
Aggregating these independent carriers increases overall throughput,
each carrier acting as an independent lane on a highway.
\textbf{(2) Multiple transceiver channels.}
Each antenna in our benchmark transmits an independent data stream
on the same two carriers. At an external PIM source, the signals
from the antennas combine before undergoing nonlinear distortion.
We study FDD configurations with two (\texttt{2TR}) or four
(\texttt{4TR}) transmit and receive channels.

\section{What is PIM?}

\textbf{The Physical Environments of Interference.}
While combining multiple carriers and multiple antennas increases 
network capacity, signals passing through physical nonlinearities mix 
with each other, degrading signal quality. This interference can be 
divided into two categories that allow  
useful modeling views on the problem: \textbf{(1) Internal:} The carriers transmitted by one antenna pass through the hardware of that antenna's own signal chain, such as coaxial
cables, duplexer filters, and RF connectors. \textbf{(2) External 
(Air-Induced):} Signals radiated from the antenna array interact with 
nearby objects in the surrounding environment metallic structures, 
buildings, or other reflective surfaces~\cite{lampu_air} and are 
reflected back into the receiver. 

\label{sec:pim}
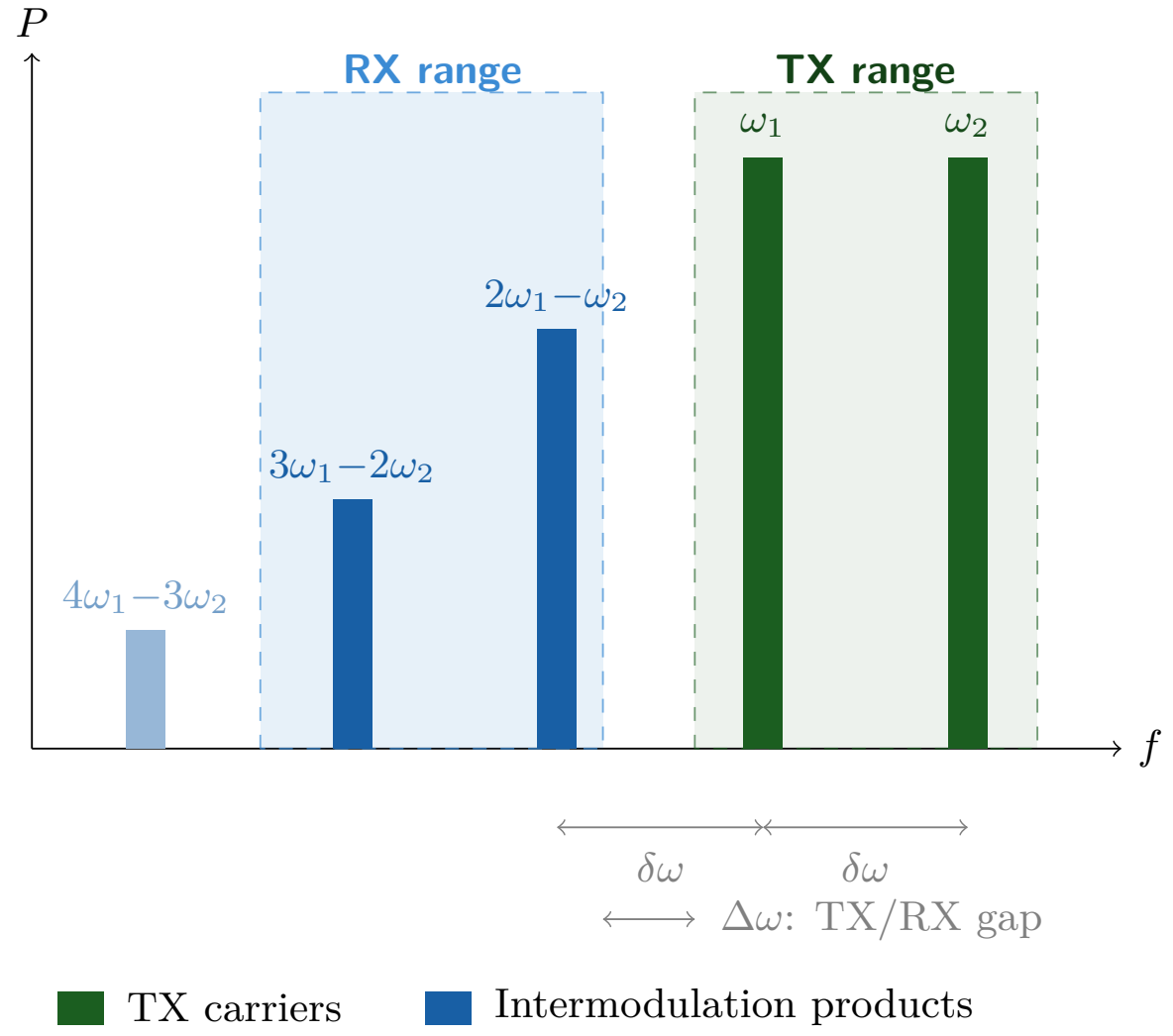
\begin{figure}[h]
\centering
\resizebox{\columnwidth}{!}{%
\begin{tikzpicture}[font=\small]
\def\axisH{5}

\draw[->] (0,0) -- (8.3, 0) node[right] {$f$};
\draw[->] (0,0) -- (0, \axisH+0.3) node[above] {$P$};

\fill[rxshade, opacity=0.12] (1.74,0) rectangle (4.35,\axisH);
\draw[rxshade, dashed, opacity=0.7] (1.74,0) rectangle (4.35,\axisH);
\node[rxshade] at (3.05, \axisH+0.15) {\textbf{RX range}};

\fill[txshade, opacity=0.08] (5.05,0) rectangle (7.66,\axisH);
\draw[txshade, dashed, opacity=0.6] (5.05,0) rectangle (7.66,\axisH);
\node[txshade!70!black] at (6.35, \axisH+0.15) {\textbf{TX range}};

\fill[txcolor] (5.42,0) rectangle (5.72,4.5);
\node[txcolor!80!black] at (5.57, 4.75) {$\omega_1$};

\fill[txcolor] (6.98,0) rectangle (7.28,4.5);
\node[txcolor!80!black] at (7.13, 4.75) {$\omega_2$};

\fill[rxpim] (3.85,0) rectangle (4.15,3.2);
\node[rxpim] at (4.0, 3.45) {$2\omega_1{-}\omega_2$};

\fill[rxpim] (2.29,0) rectangle (2.59,1.9);
\node[rxpim] at (2.44, 2.15) {$3\omega_1{-}2\omega_2$};

\fill[rxpim!45] (0.72,0) rectangle (1.02,0.9);
\node[rxpim!60] at (0.87, 1.15) {$4\omega_1{-}3\omega_2$};

\draw[<->, gray] (4.0,-0.6) -- (5.57,-0.6);
\node[gray] at (4.79,-0.9) {$\delta\omega$};
\draw[<->, gray] (5.57,-0.6) -- (7.13,-0.6);
\node[gray] at (6.35,-0.9) {$\delta\omega$};

\draw[<->, gray] (4.35,-1.3) -- (5.05,-1.3);
\node[gray, anchor=west] at (5.12,-1.3) {$\Delta\omega$: TX/RX gap};

\fill[txcolor]  (0.2,-2.1) rectangle (0.55,-1.85);
\node[right] at (0.6,-1.97) {TX carriers};
\fill[rxpim]   (3.0,-2.1) rectangle (3.35,-1.85);
\node[right] at (3.4,-1.97) {Intermodulation products};

\end{tikzpicture}
}
\caption{Frequency domain illustration of PIM in an FDD system.
Two TX carriers $\omega_1$ and $\omega_2$ generate odd-order intermodulation products that are spaced $\delta\omega$ apart: $2\omega_1{-}\omega_2=\omega_1{-}\delta\omega$, $3\omega_1{-}2\omega_2=\omega_1{-}2\delta\omega$, and so on.
}
\label{fig:pim_spectrum}
\end{figure}

Passive Intermodulation (PIM) arises when a signal passes through a 
\textbf{passive nonlinearity}\footnote{In contrast, \textbf{active 
nonlinearities} are introduced by powered components such as power 
amplifiers and mixers. Although not considered in this work, many 
cancellation approaches developed for active nonlinearities are 
directly applicable to PIM.}. Such nonlinearities can be internal, external, or 
a combination of both, as described in the previous section. When one or more signals pass through such a nonlinearity, the nonlinear 
input-output relationship generates \textbf{new frequency components} not present  in the original signal. While real nonlinearities can be arbitrarily complex, we assume their 
behavior can be captured by a power series truncated at a finite order:
\begin{equation}
    y(t) = \sum_{k=1}^{K} a_k\, x(t)^k,
    \label{eq:power}
\end{equation}
where $x(t)$ and $y(t)$ are the input and output signals at time $t$,
$k$ is the order of nonlinearity, $K$ is the highest order kept, and $a_k$ are real-valued coefficients 
determining the contribution of each order~\cite{ahmmed2023overview}. 
In the real-valued setting, the input consists of two transmit carriers 
at frequencies $\omega_1$ and $\omega_2$:
\begin{equation}
    x(t) = A_1 \cos(\omega_1 t) + A_2 \cos(\omega_2 t),
\end{equation}
where $A_1$ and $A_2$ are the amplitudes of the two carriers. As we 
show in Appendix~\ref{sec:inter_deriviation}, substituting this into 
the power series generates intermodulation products at 
$2\omega_1 - \omega_2$ and $2\omega_2 - \omega_1$, among others. These are the most harmful products because they may fall into RX range, thus interfering with useful received signal.
This happens when the two carrier frequencies are far enough apart for products to cross the TX/RX gap $\Delta\omega$ between transmit and receive ranges as illustrated in Figure~\ref{fig:pim_spectrum}. For the detailed explanation see Appendix~\ref{sec:inter_deriviation}.

The problem scales rapidly with system complexity. With $N$ carrier
frequencies, the number of 3rd order products grows as $O(N^3)$, counting the three-carrier products $\omega_i+\omega_j-\omega_k$,
filling the RX range with an increasing number of interfering 
components. With multiple transmit channels, the nonlinear response
of each external source also contains products of signals from
different antennas. A canceller must account for these cross-channel
products as well as the mixing of carrier frequencies.

\textbf{From Real-Valued to Complex Representation.} The analysis above 
identifies which spectral products are harmful and why. To describe how 
these products are canceled algorithmically, we now adopt a complex-valued 
representation of the signals. Rather than writing each carrier as an 
explicit cosine $A\cos(\omega t)$, we represent it as a complex-valued 
time series $x[t] \in \mathbb{C}$, where the real and imaginary parts 
encode the amplitude and phase of the signal at each moment in time. 
This is the standard internal representation of signals inside digital 
hardware, and it allows the cancellation problem to be expressed more 
compactly.

We consider a system with $C$ transmit antennas, each simultaneously
transmitting on two carrier frequencies $f_1$ and $f_2$. The signal
transmitted by antenna $c \in \{1, \ldots, C\}$ on carrier $f_1$ is
denoted $x_{1,c}[t]$, and the signal on carrier $f_2$ is denoted 
$x_{2,c}[t]$.

\textbf{Internal and External PIM.} It is important to note that the distinction between 
internal and external PIM is a convenient mathematical separation that 
allows different models to be applied to each case. In practice, both 
types of PIM sources coexist and their contributions arrive at the 
receiver mixed together there is no easy way to directly observe which 
part of the received interference originates from internal hardware 
nonlinearities and which part from external objects. The separation is 
nonetheless useful because the two cases have different mathematical 
structures, as we now describe.

\textbf{The received signal and noise.} Alongside the PIM, the receiver always
picks up some disturbance that is unrelated to the transmitted signals and that
we cannot model in detail. We collect all of it into a single term $\eta_c[t]$ per receive antenna $c$,
which appears in the received-signal equations below. Its dominant component is
\emph{thermal noise} - the random thermal motion of charge carriers in the
receiver's own electronics, present at any temperature above absolute zero and
independent of the received signal~\cite{proakis2008digital}. Because this
disturbance is generated inside the receiver and simply adds on top of whatever
signal arrives, it is naturally modeled as \emph{additive} and because it is the
sum of an enormous number of independent microscopic contributions, it is well
approximated as Gaussian, giving the standard additive Gaussian noise
model~\cite{tse2005fundamentals}. Other disturbances may also be present, and some may even be correlated with the
transmitted signals rather than truly random but they are either negligible next
to thermal noise or impossible to model at this level of precision, so it is treated
whatever remains as part of the same additive term. The receiver's actual target in
this frequency range the signal sent by users is likewise unrelated to the
transmitted signals that generate the PIM, so from the standpoint of estimating
the PIM it behaves as further additive noise, and we absorb it into $\eta_c[t]$
too.

\textbf{Internal PIM} arises when the two carrier signals transmitted
by a single antenna $c \in \{1,\dots,C\}$ pass through a nonlinear
hardware component that sits in that antenna's own signal chain, such
as a connector or cable feeding it, before the signal ever leaves the
transceiver. Because the nonlinearity sits inside one antenna's own
path, it only ever sees that antenna's two carriers, never the signals
of any other antenna. The combined signal at the input of
such a nonlinearity is:
\begin{equation}
    z_c[t] = x_{1,c}[t]\, e^{j2\pi f_1 t/f_s}
           + x_{2,c}[t]\, e^{j2\pi f_2 t/f_s},
           \label{eq:int_pim}
\end{equation}
where $x_{1,c}[t]$ and $x_{2,c}[t]$ are the complex-valued signals
transmitted by antenna $c$ on carriers $f_1$ and $f_2$ respectively,
and the factors $e^{j2\pi f_1 t/f_s}$ and $e^{j2\pi f_2 t/f_s}$ shift each
signal to its corresponding carrier frequency. Here $t$ counts samples, $f_s$ is how many samples arrive per second, and
  $f_1$, $f_2$ are the tone frequencies counted from the middle of the band
  that the signal covers.
  
The nonlinearity acts on $z_c[t]$ and produces a distorted output $y_c[t]$ containing intermodulation products. The interference received at antenna $c$ 
is then:
\begin{equation}
    \tilde{r}_{\mathrm{PIM-int},c}[t] = y_c[t] + \eta_c[t],
\end{equation}
where $\eta_c[t]$ is noise.

\textbf{External PIM} arises when the transmitted signals from all 
antennas propagate through the air and superimpose at an external 
object, such as a metallic structure in the environment, before the 
nonlinearity acts. We assume there are $N_P$ such external objects, 
indexed by $s \in \{1, \ldots, N_P\}$. We denote by $\psi_{s,1}[t]$ 
and $\psi_{s,2}[t]$ the aggregated contributions from all antennas 
at source $s$ on carriers $f_1$ and $f_2$ respectively:
\begin{equation}
    \psi_{s,\ell}[t] = \sum_{c=1}^{C} a_{s,\ell,c}\, x_{\ell,c}[t],
    \quad \ell \in \{1, 2\},
    \label{eq:ext_pim}
\end{equation}
where $\ell \in \{1, 2\}$ indexes the two carriers, and $a_{s,\ell,c} \in
\mathbb{C}$ is a complex-valued scalar capturing the attenuation and
phase shift experienced by the signal from transmit antenna $c$ as it
travels to source $s$ on carrier $f_\ell$. The total signal arriving at
source $s$ is then:
\begin{equation}
    z_s[t] = \psi_{s,1}[t]\, e^{j2\pi f_1 t/f_s}
           + \psi_{s,2}[t]\, e^{j2\pi f_2 t/f_s}.
\end{equation}
The nonlinearity of source $s$ acts on this aggregate signal $z_s[t]$, 
producing a distorted output $y_s[t]$ containing intermodulation 
products at the receive frequency. Comparing the two cases makes the 
key mathematical distinction clear: whereas in the internal case the 
nonlinearity sees only the signals of a single antenna, in the external 
case it sees the channel-weighted \emph{sum} of signals from all $C$
antennas simultaneously, with their relative strengths and phases
determined by the propagation coefficients $a_{s,\ell,c}$.

The distorted output $y_s[t]$ of each external source then propagates 
back through the air to each receive antenna. The total interference 
received at antenna $c$ is the sum of contributions from all $N_P$ 
sources:
\begin{equation}
    \tilde{r}_{\mathrm{PIM-ext},c}[t] = \sum_{s=1}^{N_P} b_{s,c}\, y_s[t]
    + \eta_c[t],
\end{equation}
where $b_{s,c} \in \mathbb{C}$ captures the attenuation and phase shift
of the return path from source $s$ to receive antenna $c$, and
$\eta_c[t]$ is noise.

\section{PIM Modeling}
\label{sec:pim_modeling}
Let $\mathbf{z}[t] = \left(z_1[t], \ldots, z_C[t]\right)$ denote the combined two-carrier transmit signals of all $C$ antennas at time $t$ (Equation~\ref{eq:int_pim}). We assume the PIM interference
$\tilde{r}_{\mathrm{PIM},c}[t]$ is observed directly at the receiver.
A parametric model $f_{\boldsymbol{\theta}}$ maps a window of the transmitted signals around $t$ to an estimate of this interference at each receive antenna $c$:
\begin{equation}
    \hat{r}_{\mathrm{PIM},c}[t] = f_{\boldsymbol{\theta},c}\!\left(\mathbf{z}[t-\tau_1], \dots, \mathbf{z}[t+\tau_2]\right),
    \label{eq:pim_main}
\end{equation}
where $\boldsymbol{\theta}$ is the set of model parameters to be
estimated, and $\tau_1, \tau_2 \geq 0$ set how far the model looks back (its memory) and ahead.
The parameters $\boldsymbol{\theta}$ can be estimated by any
optimization procedure that minimizes a loss between the estimate and the observed interference, such as the one defined next.

Since PIM cancellation is only required in the receive frequency 
range, we apply a frequency filter $h[t]$ to the received signal 
to isolate the harmful components before computing the loss. The 
filtered received signal and its estimate are denoted 
$\bar{r}_{\mathrm{PIM},c}[t] = (h * \tilde{r}_{\mathrm{PIM},c})[t]$
and $\hat{\bar{r}}_{\mathrm{PIM},c}[t] = (h * \hat{r}_{\mathrm{PIM},c})[t]$
respectively. We then minimize the MSE over a window of $T$ samples and all $C$ antennas:
\begin{equation}
    \hat{\boldsymbol{\theta}} = \argmin_{\boldsymbol{\theta}}\,
    \frac{1}{CT}\sum_{c=1}^{C}\sum_{t=1}^{T}
    \left| \bar{r}_{\mathrm{PIM},c}[t] -
    \hat{\bar{r}}_{\mathrm{PIM},c}[t]
    \right|^2.
    \label{eq:loss}
\end{equation}

\textbf{Cancellation.} Once the model is trained, cancellation is a subtraction.
The learned $f_{\boldsymbol{\theta}}$ produces an estimate
$\hat{r}_{\mathrm{PIM},c}[t]$ of the interference at each receive antenna, and we
subtract it from the received signal to recover a cleaned output:
\begin{equation}
    r_{\mathrm{clean},c}[t] = \tilde{r}_{\mathrm{PIM},c}[t]
    - \hat{r}_{\mathrm{PIM},c}[t].
    \label{eq:cancellation}
\end{equation}
The better the estimate matches the true interference, the more of it cancels and
the less remains on top of the receiver's target signal. The interference outside
it is removed by filtering regardless, so only the error at the harmful
frequencies affects the cleaned output.

\textbf{Sufficiency of MSE without filter.} In practice, we find that applying the filter before computing the
loss leads to faster and more stable convergence, as the model is 
not required to fit frequency components outside the receiver range. 
Nonetheless, MSE objective remains a valid surrogate for 
the unfiltered case. To see why, note that by Parseval's theorem, 
minimizing the unfiltered time-domain MSE is equivalent to 
minimizing the integrated squared error across all frequencies:
\begin{align}
    &\frac{1}{T}\sum_{t=1}^{T} \left| \tilde{r}_{\mathrm{PIM},c}[t] -
    \hat{r}_{\mathrm{PIM},c}[t] \right|^2 \nonumber \\
    &\quad \propto \int_{-f_s/2}^{f_s/2} |Y(f) - \hat{Y}(f)|^2\, df,
\end{align}
where $Y(f)$ and $\hat{Y}(f)$ are the Fourier transforms of the
received and estimated interference respectively, and $f_s$ is the sampling rate. Since the receive
frequency range $f_{\mathrm{PIM}}$ is a subset of all frequencies,
the total error is an upper bound on the error at the
harmful PIM frequencies:
\begin{align}
    \int_{f_{\mathrm{PIM}}} |Y(f) - \hat{Y}(f)|^2\, df  \leq \nonumber \\
    \int_{-f_s/2}^{f_s/2} |Y(f) - \hat{Y}(f)|^2\, df.
\end{align}

Driving the unfiltered MSE to zero therefore also removes the error at the harmful frequencies, so it is a valid objective. With finite capacity, however, the out-of-band components compete for the model's capacity, which is consistent with the faster and more stable training we observe with the filter.

\textbf{Complex or real-valued representation.} All signals here are
complex-valued, which leaves a design choice,  use complex algebra, or
\emph{flatten} each time step into a real-valued vector of length
$2C$ (the real and imaginary parts of the combined signal $z_c[t]$ of each of the $C$ antennas) and use
ordinary real-valued math. Which option is preferable, or even available,
depends on the model. One important consideration is that signal magnitude $|\cdot|$ could be 
a valuable nonlinear primitive as it arises directly in the derivation of the
harmful frequencies (Appendix~\ref{sec:inter_deriviation}) and it cannot be
produced by conjugate-free complex multiplication alone. Polynomial models then must encode this dependence
explicitly, the GMP~\cite{morgan2006gmp}, for instance, multiplies the signal by integer powers of
its own magnitude, building it in \emph{by construction}. A
deep-learning model can instead recover it from flattened data, at the cost of
more parameters.

Flattening might seem to discard the phase coupling between the real and
imaginary parts, however, as we show in Appendix~\ref{app:conv_quadrature}, a
real-valued convolution with full channel connectivity reproduces exactly the
cross-terms of a complex-valued convolution, at identical compute but twice the
parameters. We therefore adopt this real-valued representation for our
deep-learning models, which keeps the network in real arithmetic. We note that complex algebra
may still be beneficial, since it naturally regularizes the model and reduces the
parameter count, we leave this as an open question for future work.

\subsection{Modeling Approaches}
\label{sec:modeling-approaches}
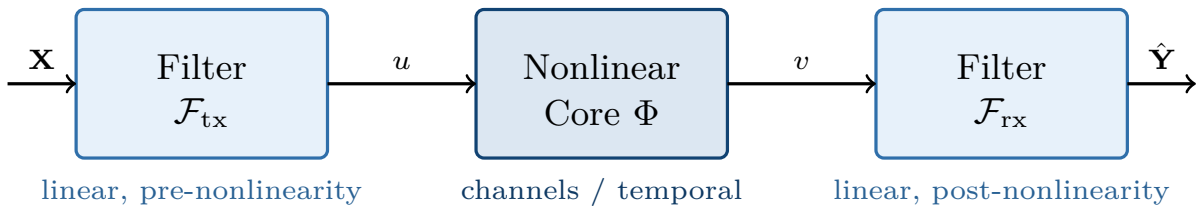
\begin{figure}[hb]
\centering
\resizebox{\columnwidth}{!}{%
\begin{tikzpicture}[font=\small]
\def\bw{2.2}   
\def\bh{1.3}   
\def\hbw{1.1}  

\def\xa{0}      
\def\xb{3.5}    
\def\xc{7.0}    

\draw[thick, rounded corners=2pt, fill=rxshade!12, draw=rxshade!80!black]
  (\xa-\hbw,-\bh/2) rectangle (\xa+\hbw,\bh/2);
\node at (\xa,0.15) {Filter};
\node at (\xa,-0.25) {$\mathcal{F}_{\mathrm{tx}}$};

\draw[thick, rounded corners=2pt, fill=rxpim!15, draw=rxpim!70!black]
  (\xb-\hbw,-\bh/2) rectangle (\xb+\hbw,\bh/2);
\node at (\xb,0.15) {Nonlinear };
\node at (\xb,-0.25) {Core $\Phi$};

\draw[thick, rounded corners=2pt, fill=rxshade!12, draw=rxshade!80!black]
  (\xc-\hbw,-\bh/2) rectangle (\xc+\hbw,\bh/2);
\node at (\xc,0.15) {Filter};
\node at (\xc,-0.25) {$\mathcal{F}_{\mathrm{rx}}$};

\draw[->, thick] (\xa-\hbw-0.6,0) -- (\xa-\hbw,0)
  node[midway, above, font=\scriptsize] {$\mathbf{X}$};
\draw[->, thick] (\xa+\hbw,0) -- (\xb-\hbw,0)
  node[midway, above, font=\scriptsize] {$u$};
\draw[->, thick] (\xb+\hbw,0) -- (\xc-\hbw,0)
  node[midway, above, font=\scriptsize] {$v$};
\draw[->, thick] (\xc+\hbw,0) -- (\xc+\hbw+0.6,0)
  node[midway, above, font=\scriptsize] {$\hat{\mathbf{Y}}$};

\node[font=\scriptsize, text=rxshade!70!black] at (\xa,-\bh/2-0.3) {linear, pre-nonlinearity};
\node[font=\scriptsize, text=rxpim!60!black] at (\xb,-\bh/2-0.3) {channels / temporal};
\node[font=\scriptsize, text=rxshade!70!black] at (\xc,-\bh/2-0.3) {linear, post-nonlinearity};
\end{tikzpicture}
}
\caption{The WH or Wiener--Hammerstein structure. A linear TX filter $\mathcal{F}_{\mathrm{tx}}$ shapes the input $\mathbf{X}$, a nonlinear
core $\Phi$ models the nonlinear PIM generation and the interactions between channels, and a second linear RX filter
$\mathcal{F}_{\mathrm{rx}}$ outputs the PIM estimate $\hat{\mathbf{Y}}$ (Equation~\ref{eq:wh_structure}).}
\label{fig:wh_structure}
\end{figure}

The map $f_\theta$ in Equation~\ref{eq:pim_main} can take many forms, but the way
PIM is physically generated points to one structure in particular. The signal
propagates through some environment, then meets a nonlinearity and partially
reflects, the reflected and non-reflected parts then continue to propagate. This
is exactly the classical \emph{Wiener--Hammerstein (WH)} structure: (1)~a linear
filter, (2)~a nonlinearity, and (3)~a second linear filter (Figure~\ref{fig:wh_structure}). This structure has
long been applied to power amplifiers and PIM
distortion~\cite{morgan2006gmp, lampu_cancellation_2023, lampu_air, ahmmed2023overview}.
The translation to a machine-learning vocabulary is direct:
\emph{convolution $\rightarrow$ nonlinear transformation $\rightarrow$ convolution}. This
leaves us with some clear design choices: \textbf{(1)} how to model the nonlinearity, \textbf{(2)} whether
it should be memoryless or instead depend on previous steps, and \textbf{(3)} how it captures
channel and carrier interactions. For example, an RNN can approximate convolutional filters and capture memory effects on its own, but whether it is a good choice is an open question~\cite{xie2021deepfilteringdnncnn}. Our results (\S\ref{sec:results}) indicate that explicit filters remain beneficial.

Within this template, a model is fixed by three design choices, which we use as
the axes along which we compare classical and deep learning models:

\textbf{Form of the nonlinearity.} The physics makes signal magnitude
  the essential primitive. Writing a transmitted signal as a complex sample
  $x$, the dominant third-order distortion is proportional to $|x|^2 x$, the
  signal scaled by its own squared magnitude, a term that requires the complex
  conjugate $x^{*}$ and so cannot arise from conjugate-free complex
  multiplication. The GMP builds this in by construction~\cite{morgan2006gmp}, a
  deep learning  block must instead recover it, either from a real-valued (flattened)
  input~\cite{rawat2010rvtdnn} or from complex-valued
  parameters~\cite{trabelsi2018complex, yang2026complexpim}.
  
\textbf{Memory.} Whether the nonlinearity acts only on the present
  sample or also on past ones. Memory can sit outside the nonlinearity in the
  filters of classical models~\cite{lampu_cancellation_2023}, or in a fixed
  delay window feeding a feedforward network~\cite{rawat2010rvtdnn}, or it can be
  fused with the nonlinearity, as in sequential recurrent and attention-based
  models~\cite{hochreiter1997lstm, vaswani2017attention}.

\textbf{Channel and carrier interactions.} How the model mixes the
  multiple antennas and carriers that combine at the source
  (Equation~\ref{eq:ext_pim}).  Basis-function models such as the GMP handle
  these interactions with an explicit term per antenna-and-carrier combination,
  so the number of coefficients grows rapidly with the antenna
  count~\cite{lampu_air, lampu_cancellation_2023},  this growth is the
  motivation for the low-complexity cascade of~\cite{lampu_cancellation_2023}, and for
  the deep learning based models.

\begin{table}[hb!]
\centering
\caption{Benchmarked models and the main design choice each is meant to probe.}
\label{tab:models}
\setlength{\tabcolsep}{4pt}
\begin{tabularx}{\columnwidth}{@{}lX@{}}
\toprule
\textbf{Model} & \textbf{Design choice tested} \\
\midrule
\addlinespace
\multicolumn{2}{@{}l}{\textbf{Neural baselines}} \\
\addlinespace
\midrule
RNN         & GRU core without the WH filters~\cite{cho2014learning} \\
TR (ct) & Self-attention core (channel, then temporal) without the WH filters~\cite{vaswani2017attention} \\
\midrule
\addlinespace
\multicolumn{2}{@{}l}{\textbf{WH-family} (conv $\rightarrow$ block $\rightarrow$ conv)} \\
\addlinespace
\midrule
WH-Poly & Polynomial centre with external filters~\cite{lampu_cancellation_2023} \\
WH-1D~\cite{li2025neuralnetworkbasedframework}  & Channel mixing: a dense convolution over all antennas \\
WH-2D~\cite{li2025neuralnetworkbasedframework}   & Channel and short-term mixing: a dense convolution over all antennas and 7 time steps \\
WH-RNN  & Nonlinearity learned by an RNN \\
WH-TR (c)  & Channel attention between the filters \\
WH-TR (t) & Temporal attention between the filters \\
WH-TR (ct) & Channel, then temporal attention between the filters \\
\addlinespace
\bottomrule
\end{tabularx}
\end{table}

\section{Literature review}\label{sec:review}

We organise prior work along the design axes of the Wiener--Hammerstein
template introduced above: the form of the nonlinearity, where memory is
modelled, and how channels are mixed.

\paragraph{Model-based cancellation.} Signal-processing approaches rely on
polynomial and Volterra-type behavioural models, which encode the
magnitude-dependent nonlinearity explicitly, often arranged as cascades that
mirror the physical path of PIM generation~\cite{ahmmed2023overview}. For
air-induced PIM in FDD MIMO, every external source sees a channel-weighted sum
of all antennas, so the number of basis-function coefficients grows rapidly
with the number of antennas~\cite{lampu_air}.
Lampu et al.~\cite{lampu_cancellation_2023} address this with a
low-complexity cascade in which a spline-interpolated lookup-table
nonlinearity sits between linear stages and is adapted with the
least-mean-squares (LMS) algorithm, validated on real RF measurements. Tensor-train decompositions have been proposed to compress the number of
coefficients further in massive MIMO~\cite{10758461}. Our
\texttt{WH-Poly} baseline is a simplified member of this family: a memoryless
polynomial core between learnable filters. It shares the Wiener--Hammerstein structure of the cascade of~\cite{lampu_cancellation_2023} but combines the antennas at a different point. In that cascade, as in the physical model~\cite{lampu_air}, per-antenna filters feed the sum of all antennas into the nonlinearity. \texttt{WH-Poly} instead applies its nonlinearity to each antenna separately and combines the antennas only linearly afterwards, so it cannot form products of different antennas (\S\ref{sec:model-families}).

\paragraph{Neural cancellation.} Neural approaches differ mainly in where they
place memory and how they mix channels. Jang et al.\ model third-order PIM with
a focused time-delay neural network~\cite{jang_pimd_2019}, where memory comes
from a fixed window of past samples feeding a feedforward network, the same
idea earlier applied to digital predistortion~\cite{rawat2010rvtdnn}.
Li et al.\ instead target cross-antenna coupling, using depthwise-separable and
dilated convolutions to mix antennas and subcarriers with about 11k
parameters~\cite{li2025neuralnetworkbasedframework}. Our \texttt{WH-1D} and
\texttt{WH-2D} cores follow this channel-mixing idea. Yang et al.\ process
complex I/Q samples with a complex-valued network~\cite{yang2026complexpim},
which raises the question of whether a real-valued representation loses phase
coupling; Appendix~\ref{app:conv_quadrature} shows that it does not. Recurrent networks are well established for digital predistortion, a closely
related nonlinear modelling problem, where GRU- and LSTM-based models are
among the standard baselines~\cite{wu2024opendpd}. Yet recurrent and
attention-based cores have received little attention for PIM, and we include
them as \texttt{RNN}, \texttt{WH-RNN} and the \texttt{WH-TR} variants.

\paragraph{The gap.} Each of these works is evaluated on its own signal model,
dataset and metric, the data are rarely released. Moreover, it is unclear what contributes most to the
reported gains: the nonlinearity, the memory mechanism or the channel
mixing. We take a first step by expressing these models as instances of one
template, so that they differ along these three axes, and comparing them under a common protocol on open data.

\section{Benchmark}
\label{sec:benchmark}
This section describes the benchmarked models (\S\ref{sec:model-families}), the datasets (\S\ref{sec:datasets}) and the evaluation metrics (\S\ref{sec:metrics}).

\subsection{Models}
\label{sec:model-families}

We now switch from the per-sample scalar notation of \S\ref{sec:pim_modeling} to a batched tensor notation better suited to describing architectures.
 Let $\mathbf{X}\in\mathbb{R}^{B\times T\times C\times 2}$ denote a batch of $B$ length-$T$ sequences of the complex I/Q transmit reference
 observed on $C$ antennas, where the last axis stores the real and imaginary parts. $\mathbf{X}$ stacks the combined per-antenna transmit signals $z_c[t]$ of Equation~\ref{eq:int_pim} over antennas $c=1,\dots,C$, whether the PIM is internal or external.
  Correspondingly, let $\hat{\mathbf{Y}}$ denote the model's PIM estimate of the same shape, stacking $\hat{r}_{\mathrm{PIM},c}[t]$ 
  of Equation~\ref{eq:pim_main} the same way.

Throughout, let $\mathcal{F}_{\mathrm{rx}},\mathcal{F}_{\mathrm{tx}}$ define RX and TX filters respectively and $\Phi$ nonlinear core, 
represented as a polynomial or neural network. Then all members of the \texttt{WH} family can be defined as:
\begin{equation}
  \hat{\mathbf{Y}}
  =
  \mathcal{F}_{\mathrm{rx}}
  \bigl(
    \Phi
    \bigl(
      \mathcal{F}_{\mathrm{tx}}(\mathbf{X})
    \bigr)
  \bigr),
\label{eq:wh_structure}
\end{equation}
Learnable linear filters $\mathcal{F}_{\mathrm{tx}}$ and $\mathcal{F}_{\mathrm{rx}}$ are independently applied on each channel, where $\Phi$ may mix temporal or channel dimensions. This filter structure is identical across all WH models.

Below we first describe the shared linear filters, then the nonlinear cores that instantiate $\Phi$,
organized by architecture family. Here we keep the description at the
conceptual level.

Exact equations, layer configurations and
hyperparameters for every model are given in
Appendix~\ref{app:model_details}, together with a block diagram of each model (Figures~\ref{fig:scheme_filters}--\ref{fig:scheme_tr_ct}).

\subsubsection{Filters}
The modules $\mathcal{F}_{\mathrm{tx}}$ and $\mathcal{F}_{\mathrm{rx}}$ are learnable per-transceiver FIR filters,
or equivalently convolutional layers along time.
They act independently on each of the $C$ channels and leave the tensor layout
$(B,T,C,2)$ unchanged, in particular, they never mix across
transceivers.
In the Wiener--Hammerstein interpretation,
$\mathcal{F}_{\mathrm{tx}}$ captures linear memory before the
nonlinearity, while
$\mathcal{F}_{\mathrm{rx}}$ models linear memory after it.
Each filter looks at a short sequence of samples anchored to  the current time stamp (Appendix~\ref{app:model_filters}).
The nonlinear core $\Phi$ then focuses on distortion and possibly inter-channel mixing. The core $\Phi$ itself operates on tensors of shape $(B,T,C,2)$ and
returns a tensor of the same shape.
It is responsible for the nonlinear modeling and, depending on the
variant, for instantaneous or delayed mixing across channels and
time.

\subsubsection{Polynomial and Convolutional Cores}

\textbf{\texttt{WH-Poly}: polynomial cross-channel regression.}
The core expands each filtered complex sample $u$ into odd-order powers
($u$, $u|u|^2$, $u|u|^4$) and forms a learned linear combination of
these basis functions across all input channels. The mapping is
memoryless in time. It combines all $C$ transceivers at each instant, but only linearly and after the nonlinearity: every basis function involves a single antenna, so the core cannot form products of different antennas, which external PIM contains (Equation~\ref{eq:ext_pim}).

\begin{figure}[t]
\centering
\resizebox{\columnwidth}{!}{%
\begin{tikzpicture}[font=\small]
\def\cw{0.4}
\foreach \r in {0,1,2,3} {
  \foreach \c in {0,1,2,3,4} {
    \pgfmathtruncatemacro{\hl}{(\c==2)}
    \ifnum\hl=1
      \draw[fill=rxpim!35, draw=rxpim!70!black, thick] (\c*\cw,-\r*\cw) rectangle ++(\cw,\cw);
    \else
      \draw[fill=rxshade!8, draw=gray!40] (\c*\cw,-\r*\cw) rectangle ++(\cw,\cw);
    \fi
  }
}
\node[font=\tiny] at (2*\cw+0.5*\cw, 0.55) {time $\rightarrow$};
\node[draw, circle, fill=white, inner sep=0.5pt, font=\tiny, minimum size=0.28cm] (nlA) at (2*\cw+0.5*\cw, -4*\cw-0.4) {$\sigma$};
\draw[->, thick] (2*\cw+0.5*\cw, -4*\cw) -- (nlA);
\node[draw=outpim!70!black, thick, fill=outpim!30, minimum width=0.4cm, minimum height=0.4cm, inner sep=0] (outA) at (2*\cw+0.5*\cw, -4*\cw-0.9) {};
\draw[->, thick] (nlA) -- (outA);
\node[font=\tiny] at (2*\cw+0.5*\cw, -4*\cw-1.25) {output at $t \in \mathbb{R}^{2C}$};
\node[font=\tiny, rotate=90] at (-0.3, -1.5*\cw) {channels $C$};
\node[font=\tiny] at (2*\cw+0.5*\cw, -4*\cw-1.5) {\textbf{(a) WH-1D}};

\def\dx{2.7}
\foreach \r in {0,1,2,3} {
  \foreach \c in {0,1,2,3,4} {
    \pgfmathtruncatemacro{\hl}{(\c>0)*(\c<4)}
    \ifnum\hl=1
      \draw[fill=rxpim!35, draw=rxpim!70!black, thick] (\dx+\c*\cw,-\r*\cw) rectangle ++(\cw,\cw);
    \else
      \draw[fill=rxshade!8, draw=gray!40] (\dx+\c*\cw,-\r*\cw) rectangle ++(\cw,\cw);
    \fi
  }
}
\node[font=\tiny] at (\dx+2*\cw+0.5*\cw, 0.55) {time $\rightarrow$};
\node[draw, circle, fill=white, inner sep=0.5pt, font=\tiny, minimum size=0.28cm] (nlB) at (\dx+2*\cw+0.5*\cw, -4*\cw-0.4) {$\sigma$};
\draw[->, thick] (\dx+2*\cw+0.5*\cw, -4*\cw) -- (nlB);
\node[draw=outpim!70!black, thick, fill=outpim!30, minimum width=0.4cm, minimum height=0.4cm, inner sep=0] (outB) at (\dx+2*\cw+0.5*\cw, -4*\cw-0.9) {};
\draw[->, thick] (nlB) -- (outB);
\node[font=\tiny] at (\dx+2*\cw+0.5*\cw, -4*\cw-1.25) {output at $t \in \mathbb{R}^{2C}$};
\node[font=\tiny] at (\dx+2*\cw+0.5*\cw, -4*\cw-1.5) {\textbf{(b) WH-2D}};
\end{tikzpicture}
}
\caption{Convolutional cores shown on a
channel$\times$time grid of the filtered input. Highlighted cells are
combined by the learned convolution weights, then passed through a
pointwise nonlinearity $\sigma$ (GELU in our implementation) to
produce the output column (all $C$ channels at time $t$) below. For clarity, (b) shows a window of three steps; the model uses $k_t=7$.}
\label{fig:cnn_cores}
\end{figure}
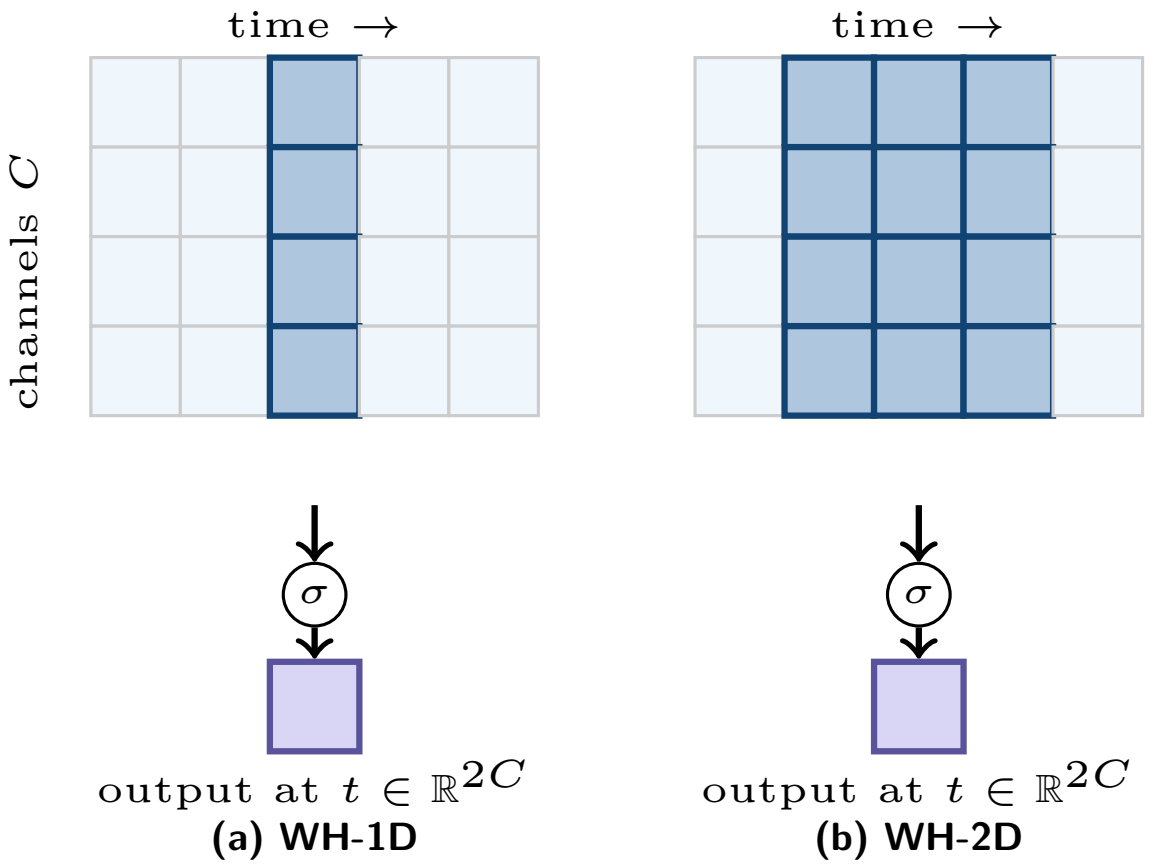

\textbf{\texttt{WH-1D} and \texttt{WH-2D}: channel-mixing convolutional cores.}
Both cores mix the $C$ transceivers through a convolution along the channel
axis, following the channel-mixing convolution idea
of~\cite{li2025neuralnetworkbasedframework}.

\texttt{WH-1D} is memoryless in time: at each time step a
convolution spanning all channels mixes their I/Q values, followed by a
pointwise nonlinearity (Figure~\ref{fig:cnn_cores}a).
\texttt{WH-2D} additionally spans a short temporal window of
$k_t$ steps, so its receptive field covers all channels over $k_t$
consecutive time steps rather than a single step
(Figure~\ref{fig:cnn_cores}b).

\subsubsection{RNN}

\begin{figure}[t]
\centering
\resizebox{0.55\columnwidth}{!}{%
\begin{tikzpicture}[font=\small]
\def\cw{0.4}
\foreach \r in {0,1,2,3} {
  \foreach \c in {0,1,2,3,4} {
    \pgfmathtruncatemacro{\hl}{(\c==2)}
    \ifnum\hl=1
      \draw[fill=rxpim!35, draw=rxpim!70!black, thick] (\c*\cw,-\r*\cw) rectangle ++(\cw,\cw);
    \else
      \draw[fill=rxshade!8, draw=gray!40] (\c*\cw,-\r*\cw) rectangle ++(\cw,\cw);
    \fi
  }
}
\node[font=\tiny] at (2*\cw+0.5*\cw, 0.55) {time $\rightarrow$};
\node[font=\tiny, rotate=90] at (-0.3, -1.5*\cw) {channels $C$};
\node[draw=rxpim!70!black, thick, rounded corners=1pt, fill=rxpim!15, minimum width=0.9cm, minimum height=0.4cm] (gruA) at (2*\cw+0.5*\cw, -4*\cw-0.5) {\tiny GRU};
\draw[->, thick] (2*\cw+0.5*\cw, -4*\cw) -- (gruA);
\node[font=\tiny] (hprevA) at (2*\cw+0.5*\cw-1.15, -4*\cw-0.5) {$h_{t-1}$};
\draw[->, thick] (hprevA) -- (gruA);
\node[font=\tiny] (hnextA) at (2*\cw+0.5*\cw+1.15, -4*\cw-0.5) {$h_t$};
\draw[->, thick] (gruA) -- (hnextA);
\node[draw=outpim!70!black, thick, fill=outpim!30, minimum width=0.4cm, minimum height=0.4cm, inner sep=0] (outA) at (2*\cw+0.5*\cw, -4*\cw-1.1) {};
\draw[->, thick] (gruA) -- (outA);
\node[font=\tiny] at (2*\cw+0.5*\cw, -4*\cw-1.45) {output at $t \in \mathbb{R}^{2C}$};
\end{tikzpicture}
}
\caption{The RNN block. At each time step, all $C$ channels are
flattened and fed to a GRU together with the hidden state $h_{t-1}$
carried from the previous step, producing the output at $t$ and the
updated state $h_t$ passed forward. \texttt{WH-RNN} and standalone
\texttt{RNN} both use this block, they differ only in whether it sits
inside the WH filter sandwich or not.}
\label{fig:rnn_block}
\end{figure}
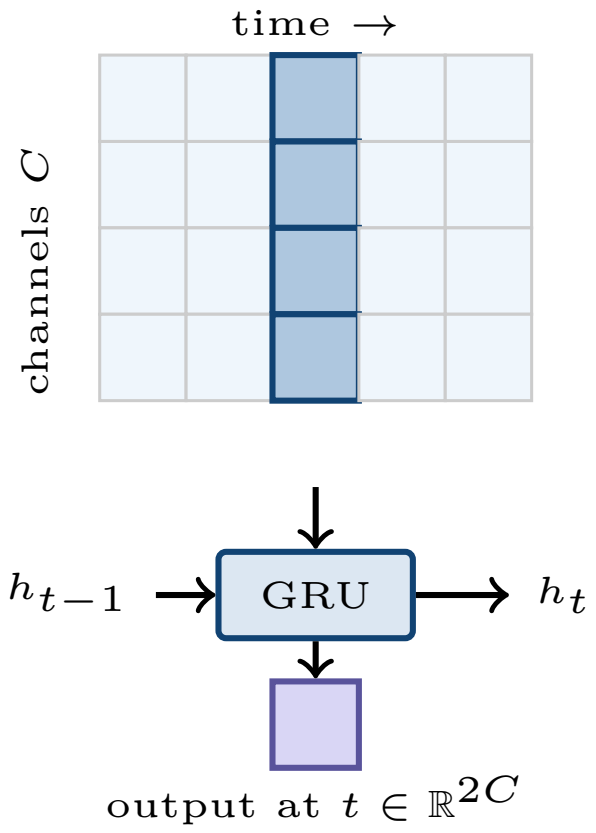

\textbf{RNN block.}
The core building block is a single-layer GRU applied along time
(Figure~\ref{fig:rnn_block}). At every time index the $C$ channels are
flattened into one real I/Q feature vector, so the GRU mixes all
channels jointly while carrying temporal memory in its hidden state.
We write $\mathcal{R}$ for this block applied over a full sequence.

\textbf{\texttt{WH-RNN}.}
Embedding the RNN block inside the WH sandwich gives
\begin{equation}
  \hat{\mathbf{Y}} = \mathcal{F}_{\mathrm{rx}}\bigl(\mathcal{R}(\mathcal{F}_{\mathrm{tx}}(\mathbf{X}))\bigr),
\end{equation}
so that cross-channel mixing and temporal memory are learned jointly
inside $\Phi$ itself, in contrast to \texttt{WH-Poly} and \texttt{WH-1D}, which are memoryless in time and rely
entirely on $\mathcal{F}_{\mathrm{tx}}, \mathcal{F}_{\mathrm{rx}}$ for
temporal structure, and to \texttt{WH-2D}, whose core sees only $k_t=7$ steps.

\subsubsection{Transformer Models}

\begin{figure}[t]
\centering
\resizebox{0.50\columnwidth}{!}{%
\begin{tikzpicture}[font=\small]
\def\cw{0.4}
\foreach \r in {0,1,2,3} {
  \foreach \c in {0,1,2,3,4} {
    \pgfmathsetmacro{\op}{0.15+0.65*exp(-(\c-2)*(\c-2)/2)}
    \draw[fill=rxpim, fill opacity=\op, draw=rxpim!70!black, thick] (\c*\cw,-\r*\cw) rectangle ++(\cw,\cw);
  }
}
\node[font=\tiny] at (2*\cw+0.5*\cw, 0.55) {time $\rightarrow$};
\node[font=\tiny, rotate=90] at (-0.3, -1.5*\cw) {channels $C$};
\foreach \c/\lbl in {0/1,1/2,2/3,3/4,4/5} {
  \node[font=\tiny] at (\c*\cw+0.5*\cw, 0.2) {$\alpha_{\lbl}$};
}
\node[draw=rxpim!70!black, thick, rounded corners=1pt, fill=rxpim!15, minimum width=0.7cm, minimum height=0.4cm, font=\tiny] (attn) at (2*\cw+0.5*\cw, -4*\cw-0.5) {attn};
\draw[->, thick] (2*\cw+0.5*\cw, -4*\cw) -- (attn);
\node[draw=outpim!70!black, thick, fill=outpim!30, minimum width=0.4cm, minimum height=0.4cm, inner sep=0] (out) at (2*\cw+0.5*\cw, -4*\cw-1.1) {};
\draw[->, thick] (attn) -- (out);
\node[font=\tiny] at (2*\cw+0.5*\cw, -4*\cw-1.45) {output at $t \in \mathbb{R}^{2C}$};
\end{tikzpicture}
}
\caption{Self-attention as input reweighting. Cell
opacity indicates the (illustrative) attention weight $\alpha_i$
assigned to each time step when forming one output, with
$\sum_i \alpha_i = 1$.  Every  output has its own distinct set of $\alpha_i$ over the whole
sequence, only one is shown here for clarity. By analogy, WH-2D mixes a fixed local window with fixed, input-independent weights.}
\label{fig:attn_blocks}
\end{figure}
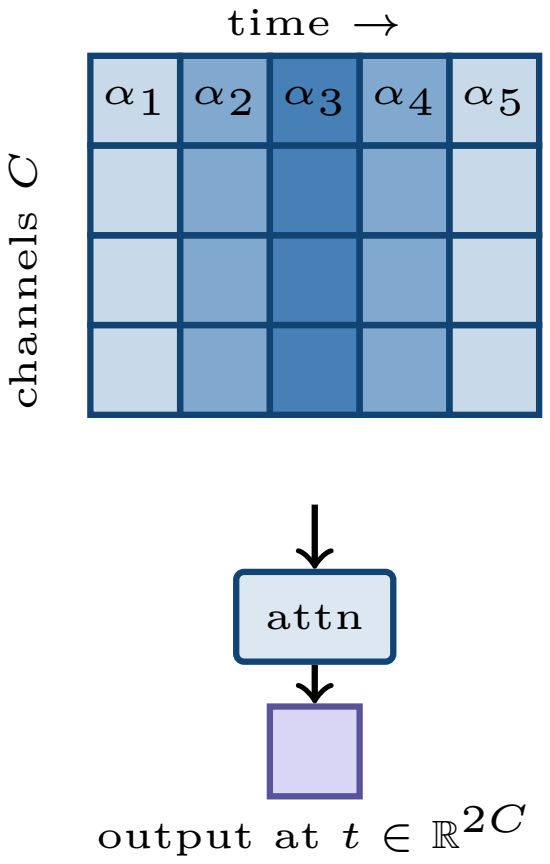
\textbf{Transformer blocks.}
The Transformer's primary mechanism is reweighting inputs via
self-attention, each output vector is a weighted sum of input vectors. 
A set of input-dependent weights $\alpha_i$ (summing to 1) is computed for
 each output vector. Unlike a convolution's fixed weights or a recurrent
unit's step-by-step processing, attention computes a set of weights
$\alpha_i$  by looking at
the entire sequence at once. The
output is a set of vectors of the same length as the input.
(Figure~\ref{fig:attn_blocks}).

\paragraph{$\Phi_{\mathrm{c}}$ (channel attention)}
At each time index, the $C$ transceiver I/Q pairs are treated as a
sequence of length $C$, so attention runs only across channels and
time indices are processed independently.

\paragraph{$\Phi_{\mathrm{t}}$ (temporal attention)}
The I/Q values of all $C$ channels at one time step are stacked into
a single vector of size $2C$, and the $T$ such vectors are treated as a
sequence of length $T$, so attention runs along the temporal axis.

\textbf{\texttt{WH-TR(*)}.}
Embedding the same blocks inside the WH sandwich gives the WH-family
Transformer cores, with \texttt{(*)} indicating which block(s) are
used and in what order:
\begin{align}
  \texttt{WH-TR(c)} &: \hat{\mathbf{Y}} = \mathcal{F}_{\mathrm{rx}}\bigl(\Phi_{\mathrm{c}}(\mathcal{F}_{\mathrm{tx}}(\mathbf{X}))\bigr), \\
  \texttt{WH-TR(t)} &: \hat{\mathbf{Y}} = \mathcal{F}_{\mathrm{rx}}\bigl(\Phi_{\mathrm{t}}(\mathcal{F}_{\mathrm{tx}}(\mathbf{X}))\bigr), \\
  \texttt{WH-TR(ct)} &: \hat{\mathbf{Y}} = \mathcal{F}_{\mathrm{rx}}\bigl(\Phi_{\mathrm{t}}(\Phi_{\mathrm{c}}(\mathcal{F}_{\mathrm{tx}}(\mathbf{X})))\bigr), \\
  \texttt{TR(ct)} &: \hat{\mathbf{Y}} = \Phi_{\mathrm{t}}(\Phi_{\mathrm{c}}(\mathbf{X})).
\end{align}
The last one, \texttt{TR(ct)}, is the standalone Transformer baseline: the same chain without the filters. It is labelled ``Transformer'' in the legend of Figure~\ref{fig:flops_combined}.
Both \texttt{WH-TR(ct)} and \texttt{TR(ct)} apply channel attention
first, factoring cross-channel coupling from longer-range temporal
dependencies.

\subsection{Datasets}
\label{sec:datasets}

\begin{figure}[ht!]
  \centering
  \includegraphics[width=\linewidth]{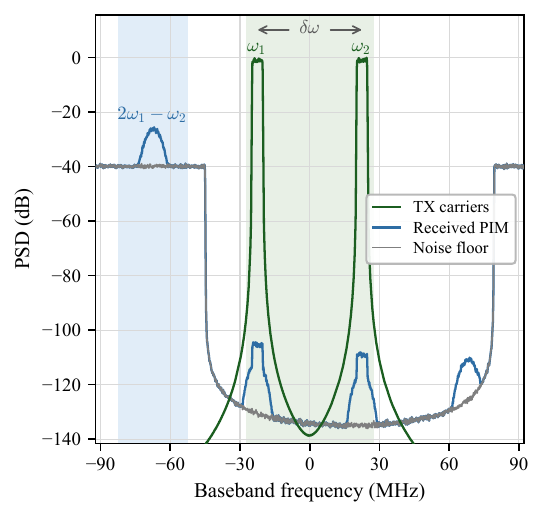}
  \caption{Power spectral density of one antenna element of the
  \texttt{4TR1EXT} dataset (4 antennas, one PIM source). The two transmit carriers
  $\omega_1$ and $\omega_2$ (green) are $5$\,MHz wide and separated by
  $\delta\omega/2\pi = 45$\,MHz around a carrier frequency of
  $1842.5$\,MHz, sampled at $184.32$\,MHz. Their third-order
  intermodulation product $2\omega_1 - \omega_2$ (blue) falls at
  $-67.5$\,MHz in baseband with a bandwidth of $15$\,MHz, i.e. three
  times the carrier bandwidth, and lies well above the noise floor
  (grey). The shaded regions mark the transmit and receive ranges. All curves are normalised to the peak of
  the transmit spectrum.
}
  \label{fig:pim_spectrum_psd}
\end{figure}

We use synthetic datasets generated using the physics-based external passive 
intermodulation (PIM) simulation approach introduced 
in  previous work~\cite{10758461, 11476793, 11003912}. 
The datasets span three configurations: (1) two antennas with two PIM sources (\texttt{2TR}),
(2) four antennas with one PIM source (\texttt{4TR1EXT}), (3) four antennas with three PIM sources (\texttt{4TR3EXT}); we call the last two the 4TR datasets. All generation details are provided in
Appendix~\ref{subsec:artificial_data_generation}.
 The data include memory effects,
  each PIM source is modeled by a third-order Volterra series whose output
  depends on the current and adjacent input samples (delays $\tau\in\{-1,0,1\}$),
  so the generated PIM is a nonlinear function of a short window of the transmit
  signal rather than of the current sample alone. Because one of these delays is $\tau=-1$, the PIM at time $t$ also depends on the next transmit sample. Figure~\ref{fig:pim_spectrum_psd} shows the spectrum of one antenna of \texttt{4TR1EXT}; the signals are sampled at 184.32\,MHz.
  Each antenna transmits its own independent data stream.
  We acknowledge that these are not real-world datasets. However, due to the lack of open PIM datasets, we rely on synthetic data instead. 
  

\subsection{Metrics and Evaluation}\label{sec:metrics}

We evaluate and compare models along three key axes: (1) residual interference
following cancellation, (2) computational cost, (3) and convergence speed. The first
directly dictates receiver performance, the second determines hardware and
deployment feasibility, and the third matters for retraining in changing environments (the offline training speed we measure is only a proxy for online adaptation). Convergence behavior is
analyzed qualitatively through visual inspection of training trajectories.

\subsubsection{Residual power in the PIM band} Our primary metric measures what
remains in the receive band after the estimate has been subtracted. For
receive antenna $c$ the residual is the cleaned output of
Equation~\ref{eq:cancellation}, restricted to the band of interest by the
same filter $h[t]$ used during training:
\begin{equation}
    e_c[t] = \bar{r}_{\mathrm{PIM},c}[t]
           - \hat{\bar{r}}_{\mathrm{PIM},c}[t].
    \label{eq:residual}
\end{equation}
We estimate its power spectral density $\hat{S}_{e_c}[k]$ by Welch's
method, using a $K_{\mathrm{FFT}} = 2048$-point Hann window with
$50\%$ overlap, and keep only the bins that fall inside the receive range,
\begin{equation}
    \mathcal{K} = \{\, k : f_k \in f_{\mathrm{PIM}} \,\}.
\end{equation}
Table~\ref{tab:tmp_results} and
Figures~\ref{fig:dyn-2tr}--\ref{fig:dyn-4tr3} use the held-out
\textbf{test} split (20\% of each recording; see
\S\ref{sec:training}).
The long test signal is cut into non-overlapping length-$T$ windows,
each window is passed through the model on its own, and the outputs are
then concatenated back together.
Welch's method runs on that joined residual, so the FFT length $2048$
need not equal $T$.
Before the spectrum is computed we rescale output signal back,
using the data preprocessing statistics,
so $P^{\mathrm{res}}$ is reported on the original signal scale.
The per-antenna residual level is the mean of the spectrum over those bins,
expressed in decibels:
\begin{equation}
    P^{\mathrm{res}}_{c} = 10\log_{10}\!\left(
      \frac{1}{|\mathcal{K}|}
      \sum_{k \in \mathcal{K}} \hat{S}_{e_c}[k]
    \right) \quad [\mathrm{dB}],
    \label{eq:resid_db}
\end{equation}
and the reported figure averages this over the $C$ transceivers:
\begin{equation}
    P^{\mathrm{res}} = \frac{1}{C} \sum_{c=1}^{C} P^{\mathrm{res}}_{c}.
    \label{eq:resid_db_avg}
\end{equation}
Lower is better: $P^{\mathrm{res}}$ is a residual \emph{level}, not a suppression ratio.
Two details of the order of operations are deliberate. The average over
frequency in Equation~\ref{eq:resid_db} is taken on the linear spectrum
before the logarithm, so that $P^{\mathrm{res}}$  reflects the total power left in the band;
averaging decibel values instead would form a geometric mean, in which a
single deep spectral null can offset a large residual elsewhere. The average
over antennas in Equation~\ref{eq:resid_db_avg}, by contrast, is taken on the
decibel values, so that every transceiver contributes equally rather than the
worst one dominating.

$P^{\mathrm{res}}$ alone is hard to judge without knowing how much interference
was there to begin with: for example, a residual of $20$\,dB means $20$\,dB of cancellation against a $40$\,dB source but only $2$\,dB against a $22$\,dB one. We therefore also report the
\emph{cancellation depth} $D$, the number of decibels the model removes
relative to doing nothing at all. Let $P^{\mathrm{in}}_c$ be the same quantity
as Equation~\ref{eq:resid_db}, but evaluated with $\hat{\bar{r}}_{\mathrm{PIM},c}
\equiv 0$, i.e. the power already present in the receive band before any
cancellation is applied, averaged over antennas exactly as in
Equation~\ref{eq:resid_db_avg} to give $P^{\mathrm{in}}$. The cancellation
depth is then
\begin{equation}
    D = P^{\mathrm{in}} - P^{\mathrm{res}} \quad [\mathrm{dB}].
    \label{eq:depth}
\end{equation}
Intuitively, $D$ answers \textit{how many dB better than doing nothing is this
model?}. The uncancelled baseline has $\hat{\bar{r}}_{\mathrm{PIM},c} \equiv 0$
by construction, so $P^{\mathrm{res}} \equiv P^{\mathrm{in}}$ and $D = 0$ for
it, while a model that removes the interference entirely drives $P^{\mathrm{res}}$
toward the noise floor and $D$ correspondingly increases.

Moreover, $D < 0$ means the model made the interference \emph{worse}
than doing nothing. $D$ alone can mislead
in the opposite direction - $P^{\mathrm{res}}$ cannot fall below the power
contributed by the in-band noise $\eta_c[t]$ (\S\ref{sec:pim}), so $D$
saturates once cancellation reaches that floor. On a dataset with a weak PIM
source this ceiling is low, so even an excellent model is capped at a modest
$D$. The largest achievable depth is $D_{\max} = P^{\mathrm{in}} - P^{\mathrm{noise}}$, where $P^{\mathrm{noise}}$ is the same quantity as $P^{\mathrm{in}}$ computed on the noise alone.
Table~\ref{tab:tmp_results} lists $P^{\mathrm{noise}}$ under each dataset
name ($17.2$\,dB for \texttt{2TR} and $17.3$\,dB for both 4TR datasets).

\subsubsection{Computational cost} As noted in \S\ref{sec:pim}, cancellation
runs on-device under real-time constraints, so we measure inference cost as floating-point operations (FLOPs)
per forward pass on a single sequence ($B=1$), counting each real
multiplication and each real addition as one FLOP. We derive the counts
analytically from each model's layers (Appendix~\ref{sec:flops}) and verify
them against PyTorch's built-in FLOP counter
(\texttt{torch.utils.flop\_counter}). Only matrix multiplications,
convolutions and attention are counted, element-wise nonlinearities add a
small, sub-dominant term and are omitted. We report how the cost scales with
the input length $T$ at fixed $C=4$, and with the number of channels $C$ at
fixed $T=512$ (Figure~\ref{fig:flops_combined}). Because FLOPs and parameter
count measure different things we also report the number of
trainable parameters. Both should be treated as hardware-agnostic proxies which ignore real memory
traffic and parallelism specific to each architecture and hardware.

\section{Training details}
\label{sec:training}

The training procedure is formulated as a supervised regression problem over multichannel IQ sequences. Each training example consists of a temporal segment of length $T$, chosen so that the model has sufficient temporal context to represent the memory effect of the PIM interference.

For each sample, the raw complex-valued signal is represented as a real-valued tensor with two channels per sample, one for the in-phase component and one for the quadrature component. A single input sample therefore has shape: $(B,\; T,\; C,\; 2)$, where $B$ is the batch size, $T$ is the temporal length, and $C$ is the number of antennas (channels). The dataset is split into train, validation, and test subsets with ratios $(0.6, 0.2, 0.2)$.

We scale inputs and targets by a single magnitude factor each:
the maximum of $\sqrt{I^2+Q^2}$ on the training split (one scale for
$X$, one for $Y$).
Those training scales are then reused for validation and test.
This is not min--max on $I$ and $Q$ separately.
Training without this scaling works worse.

The learning objective is defined on the filtered PIM response. Using the loss from Eq.~\ref{eq:loss}, the model output is compared against a target that has been processed by the same final filtering stage before the loss is computed. The training objective is therefore

$$
\mathcal{L} = \frac{1}{|\mathcal{B}|}\sum_{n \in \mathcal{B}} \left\| \hat{\bar{r}}_{\mathrm{PIM},n} - \bar{r}_{\mathrm{PIM},n} \right\|_2^2,
$$

where $\bar{r}_{\mathrm{PIM},n}$ and $\hat{\bar{r}}_{\mathrm{PIM},n}$ denote the filtered target and filtered model prediction, respectively, and the average is taken over the batch.

\begin{figure}[ht!]
    \centering
    \includegraphics[width=\linewidth]{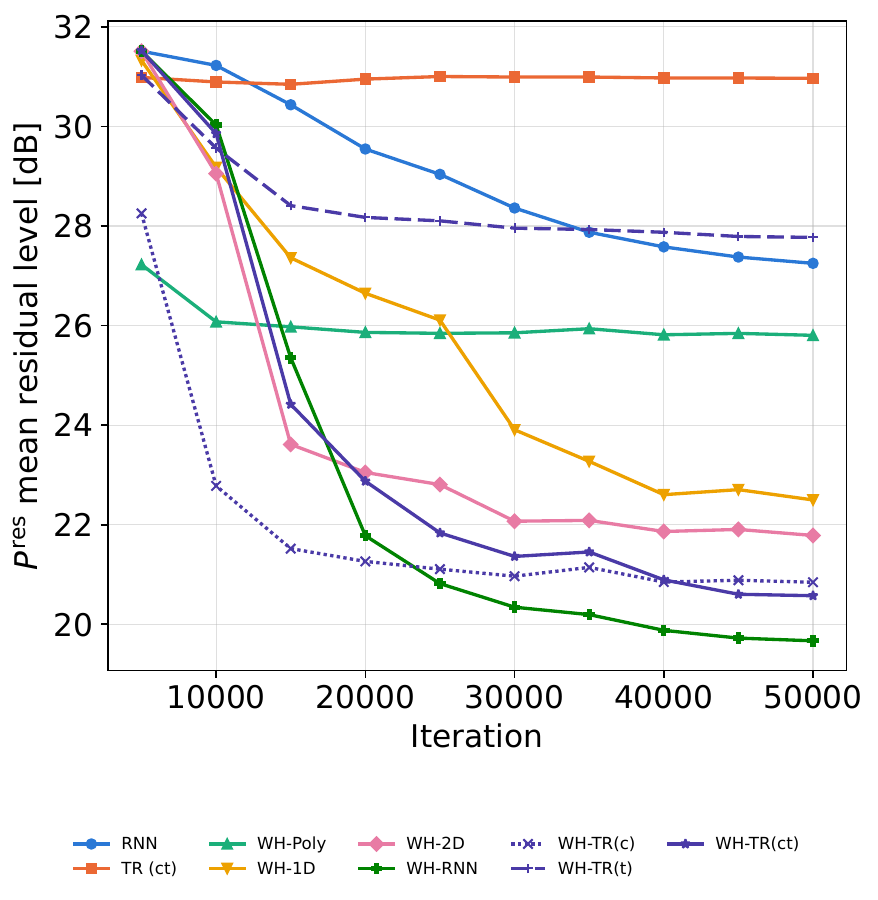}
    \caption{Mean residual power $P^{\mathrm{res}}$ during training on
    \texttt{2TR}, averaged over $5$ random seeds (lower is better), one
    curve per model. WH-TR~(c) descends fastest, while WH-RNN reaches the lowest residual, closely followed by WH-TR~(ct) and WH-TR~(c);
    \texttt{TR~(ct)} stays flat near the uncancelled level throughout,
    indicating it fails to learn cancellation on this dataset. Curves show the first $5\times10^4$ iterations.}
    \label{fig:dyn-2tr}
  \end{figure}

\begin{figure}[ht]
    \centering
    \includegraphics[width=\linewidth]{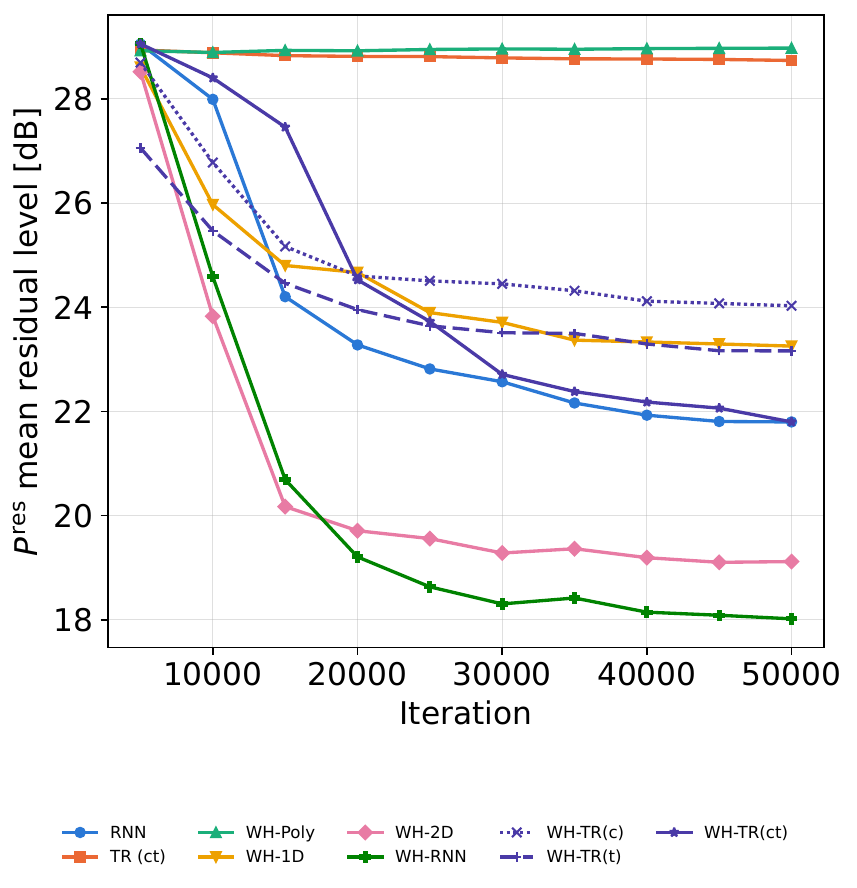}
    \caption{Mean residual power $P^{\mathrm{res}}$ during training on
    \texttt{4TR1EXT}, averaged over $5$ random seeds (lower is
    better), one curve per model. WH-RNN again reaches the lowest
    residual, followed by WH-2D; WH-Poly and
    \texttt{TR~(ct)} plateau near the uncancelled
    baseline. Curves show the first $5\times10^4$ iterations.}
    \label{fig:dyn-4tr1}
  \end{figure}

\begin{figure}[ht!]
    \centering
    \includegraphics[width=\linewidth]{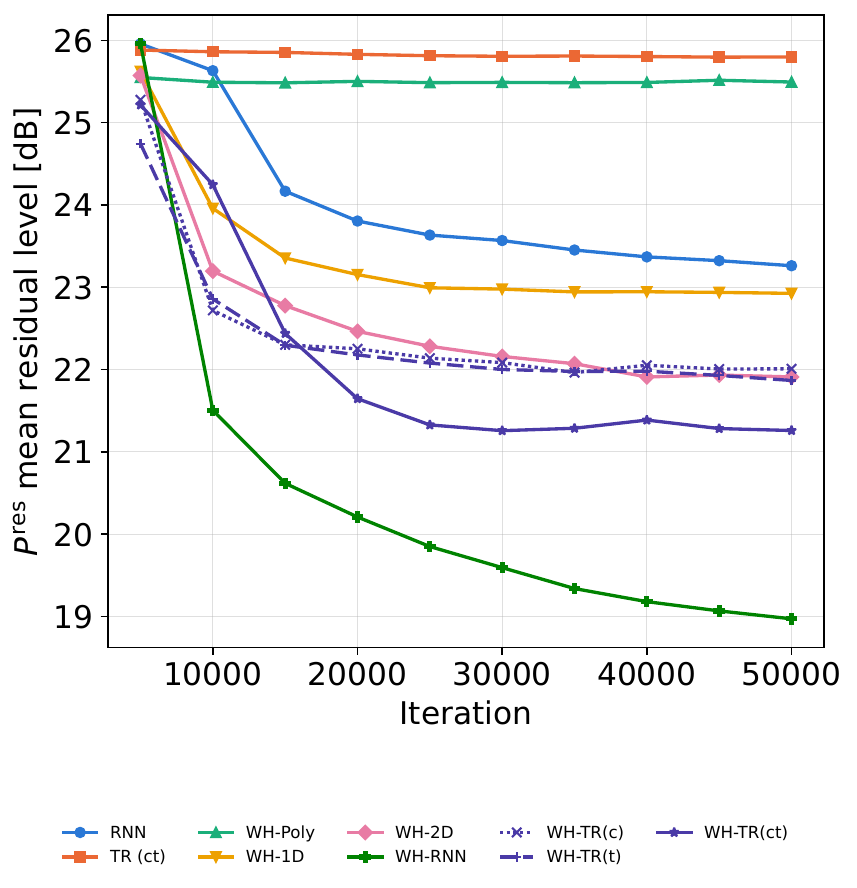}
    \caption{Mean residual power $P^{\mathrm{res}}$ during training on
    \texttt{4TR3EXT}, averaged over $5$ random seeds (lower is
    better), one curve per model. WH-RNN reaches the lowest residual,
    followed in Table~\ref{tab:tmp_results} by WH-TR~(ct). WH-Poly and \texttt{TR~(ct)}
    remain close to the uncancelled baseline throughout training. Curves show the first $5\times10^4$ iterations.}
    \label{fig:dyn-4tr3}
  \end{figure}

We train with Adam at learning rate $10^{-3}$, with no learning-rate
schedule and no weight decay.
The run lasts $5\times10^{4}$ steps; Table~\ref{tab:tmp_results} and
Figures~\ref{fig:dyn-2tr}--\ref{fig:dyn-4tr3} report the best result,
which often occurs at the final step.
All models share these settings.



\section{Results}
\label{sec:results}

\begin{table*}[htbp]
  \centering
  \caption{Cancellation quality  across the three datasets and parameter counts of the models for fixed sequence length.
  $P^{\mathrm{res}}$  is the residual power in the receive range - lower is better $\downarrow$.
  $D$ is the cancellation depth, the dB improvement over the uncancelled baseline - higher is better $\uparrow$.
  $P^{\mathrm{res}}$ reported as mean $\pm$ 95\% confidence interval over 5 seeds, $D$ is reported without its own interval, since $P^{\mathrm{in}}$ is fixed per dataset and $D = P^{\mathrm{in}} - P^{\mathrm{res}}$ is just a constant shift of $P^{\mathrm{res}}$.
  For each dataset we also specify $P^{\mathrm{noise}}$ [dB] (mean over antennas), in-band noise floor, the lower limit of $P^{\mathrm{res}}$.
  Per column, \colorbox{txcolor!15!white}{this color} marks the best value and \colorbox{orange!20!white}{this color} the second-best.}
  \label{tab:tmp_results}
  \footnotesize
  \setlength{\tabcolsep}{6pt}
  \begin{tabular}{l ccc ccc cc}
  \toprule
  & \multicolumn{3}{c}{\textbf{$P^{\mathrm{res}}$ [dB]} $\downarrow$} & \multicolumn{3}{c}{\textbf{$D$ [dB]} $\uparrow$} & \multicolumn{2}{c}{\textbf{Params}} \\
  \cmidrule(lr){2-4} \cmidrule(lr){5-7} \cmidrule(lr){8-9}
  \textbf{Model} & \shortstack{\textbf{2}\\\textbf{TR}\\\scriptsize($P^{\mathrm{noise}} \; 17.2$)} & \shortstack{\textbf{4TR}\\\textbf{1EXT}\\\scriptsize($P^{\mathrm{noise}} \; 17.3$)} & \shortstack{\textbf{4TR}\\\textbf{3EXT}\\\scriptsize($P^{\mathrm{noise}} \; 17.3$)} & \shortstack{\textbf{2}\\\textbf{TR}} & \shortstack{\textbf{4TR}\\\textbf{1EXT}} & \shortstack{\textbf{4TR}\\\textbf{3EXT}} & \textbf{2TR} & \textbf{4TR} \\
  \midrule
  WH-Poly    & $25.80 \pm 0.13$ & $28.98 \pm 0.03$ & $25.49 \pm 0.03$ & $5.69$ & $0.07$ & $0.47$ & \secondbest{$332$} & \secondbest{$688$} \\
  WH-RNN    & \best{$19.67 \pm 0.23$} & \best{$18.02 \pm 0.12$} & \best{$18.97 \pm 0.34$} & \best{$11.82$} & \best{$11.03$} & \best{$6.99$} & $440$ & $1072$ \\
  RNN        & $27.25 \pm 0.59$ & $21.80 \pm 0.99$ & $23.26 \pm 0.08$ & $4.24$ & $7.25$ & $2.70$ & \best{$120$} & \best{$432$} \\
  WH-TR~(c) & $20.84 \pm 0.34$ & $24.03 \pm 2.66$ & $22.01 \pm 0.56$ & $10.65$ & $5.02$ & $3.95$ & $2626$ & $2946$ \\
  WH-TR~(ct)& \secondbest{$20.57 \pm 0.84$} & $21.80 \pm 2.35$ & \secondbest{$21.26 \pm 0.12$} & \secondbest{$10.92$} & $7.25$ & \secondbest{$4.70$} & $2870$ & $3818$ \\
  WH-TR~(t) & $27.77 \pm 1.14$ & $23.16 \pm 3.30$ & $21.87 \pm 0.16$ & $3.72$ & $5.89$ & $4.09$ & $564$ & $1512$ \\
  TR~(ct)    & $30.97 \pm 0.17$ & $28.74 \pm 0.05$ & $25.80 \pm 0.01$ & $0.52$ & $0.31$ & $0.16$ & $2550$ & $3178$ \\
  WH-1D   & $22.50 \pm 1.97$ & $23.25 \pm 2.93$ & $22.93 \pm 0.27$ & $8.99$ & $5.80$ & $3.03$ & $340$ & $712$ \\
  WH-2D   & $21.78 \pm 0.69$ & \secondbest{$19.12 \pm 0.53$} & $21.91 \pm 0.18$ & $9.71$ & \secondbest{$9.93$} & $4.05$ & $436$ & $1096$ \\
  \bottomrule
  \end{tabular}
  \end{table*}
\begin{figure*}[ht!]
  \centering
  \includegraphics[width=0.9\linewidth]{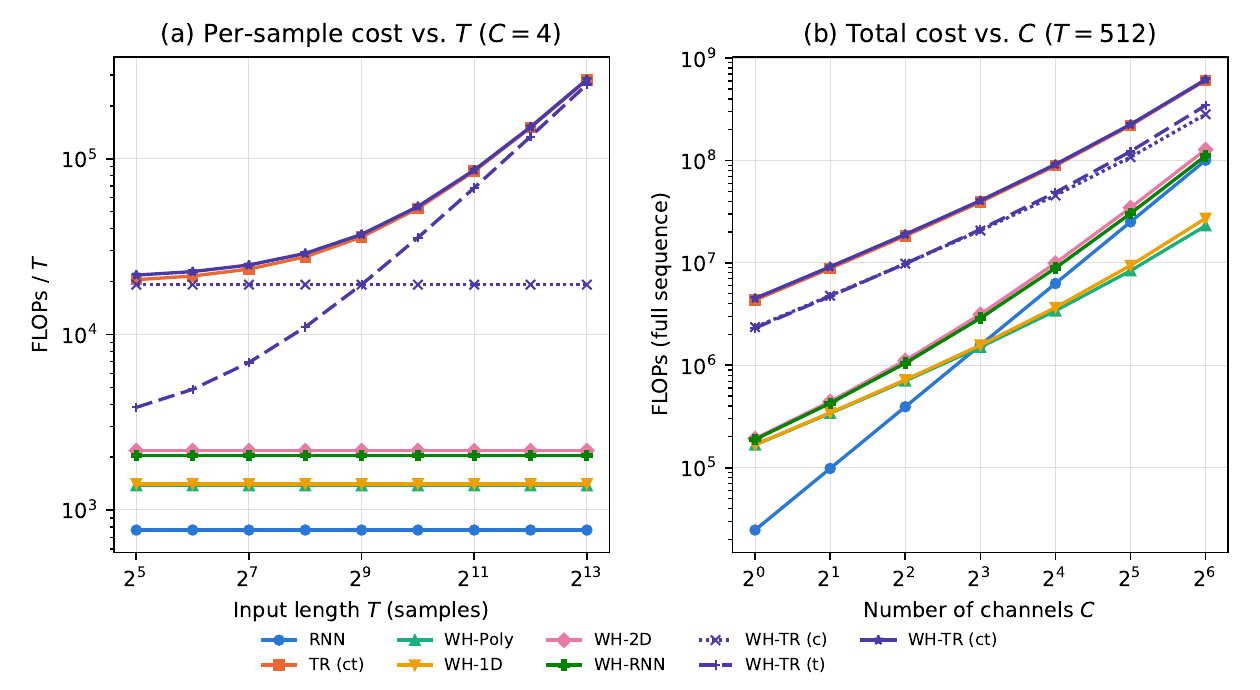}
  \caption{Analytical inference cost for one sequence. (a) FLOPs per sample versus sequence length $T$ for four channels. Only models with temporal attention increase in cost per sample as $T$ grows. The curves assume full attention over the sequence. (b) Total FLOPs versus channel count $C$ at $T=512$. The benchmark uses $C=2$ and $C=4$. Other channel counts illustrate how the models scale.}
  \label{fig:flops_combined}
\end{figure*}

Table~\ref{tab:tmp_results} reports the residual power $P^{\mathrm{res}}$
(lower is better) and the cancellation depth $D$ (higher is better) of
every model, averaged over $5$ random seeds, at fixed sequence length.

\textbf{The WH structure helps.}
In both paired comparisons, adding the WH filters to a core improves cancellation (\texttt{WH-RNN} vs.\ \texttt{RNN} and \texttt{WH-TR(ct)} vs.\ \texttt{TR(ct)}), and \texttt{WH-RNN} is the best model on all three
datasets. This is consistent with the WH cascade reflecting the physical
process of PIM formation, which our data generator also follows (\S\ref{sec:limitations}). Linear filtering of the transmit signal, a
nonlinearity, and linear filtering on the way back to the receiver
(\S\ref{sec:modeling-approaches}). 

\textbf{Linear filters matter even for models with memory.}
The RNN core can model memory effects on its own, while our Transformer cores cannot order time steps, since they use no positional encoding (Appendix~\ref{app:model_transformer}). Nevertheless, adding the TX/RX filters improves both substantially.
\texttt{WH-RNN} outperforms the standalone \texttt{RNN} on every
dataset, so the filters are not redundant even when the core has
memory of its own. Part of this gain may come from look-ahead: with ``same'' padding the filters see the next samples, which the causal GRU cannot, and the PIM of our data depends on the next sample (\S\ref{sec:datasets}). The standalone transformer \texttt{TR(ct)} fails
even on the simplest \texttt{2TR} dataset ($D < 1$\,dB), whereas
\texttt{WH-TR(ct)}, which combines the same blocks with the filters,
is among the best models there. A likely reason is that our
Transformer blocks have no positional encoding and receive ordered
temporal information only through the filters
(Appendix~\ref{app:model_transformer}).

\textbf{Filters alone are not enough.}
The filters do not do all the work, however, all WH models share the
same filters, yet their results differ widely, so the nonlinear core
matters as much as the filters. \texttt{WH-Poly} cancels part of the
PIM on \texttt{2TR} but cancels almost nothing on either 4TR dataset, where its residual stays near the uncancelled level. Its core cannot form products of different antennas (\S\ref{sec:model-families}). Because the antennas transmit independent streams (\S\ref{sec:datasets}), such products carry all but about $1/C^2$ of the third-order PIM power when the antennas reach a source with similar gains: about $94\%$ for $C=4$. Similarly,
\texttt{WH-TR(c)} is strong on \texttt{2TR} but weaker on the 4TR
sets. The filters provide the linear memory, and
the core must still be able to model the nonlinear mixing between
channels.

\textbf{More PIM sources.}
Our four-channel results suggest that cancellation becomes more
challenging with multiple PIM sources and that the choice of nonlinear
core matters more in this setting (Table~\ref{tab:tmp_results}).
\texttt{WH-RNN} performs best in both configurations. \texttt{WH-2D}
comes close with one source but falls well behind with three.

\textbf{Training dynamics.}
Some models plateau early, while others continue to improve throughout
training (Figures~\ref{fig:dyn-2tr}--\ref{fig:dyn-4tr3}). This difference
is clearest on \texttt{4TR3EXT}, where \texttt{WH-RNN} continues to
reduce residual power after most competing models have levelled off,
widening its lead. Appendix~\ref{sec:det_results} shows the training
curves with $95\%$ confidence intervals to help assess how consistently
these patterns hold across five random seeds.

\subsection{Computational complexity analysis}

Figure~\ref{fig:flops_combined} compares inference costs across models.
Appendix~\ref{sec:flops} gives the FLOP counts and their derivations.

\textbf{Attention increases computational cost.}
At four channels and $T=512$, the Transformer models require
$9.4$--$18.1$ times as many FLOPs as \texttt{WH-RNN}, yet none
achieves greater mean cancellation depth on any dataset
(Table~\ref{tab:tmp_results}). Full temporal attention also compares
every pair of time steps, so its cost per sequence grows quadratically
with sequence length.

\textbf{Linear filters improve cancellation.}
Adding TX and RX filters improves both the recurrent and Transformer
baselines on all three datasets. At four channels, the filters account
for $62.5\%$ of the FLOPs in \texttt{WH-RNN}. The gain over the
standalone RNN is $3.78$\,dB on \texttt{4TR1EXT} and $4.29$\,dB
on \texttt{4TR3EXT}.

\textbf{The nonlinear core dominates at higher channel counts.}
Each additional channel adds one TX filter and one RX filter, so
filter cost grows linearly with $C$. At fixed sequence length, the
nonlinear cores studied here scale quadratically with $C$. In
\texttt{WH-RNN}, the recurrent core costs more than both filter banks
combined from seven channels onward. Reducing the cost of the core
therefore becomes increasingly important as channel count grows.

\textbf{WH-RNN balances cancellation quality and cost.}
\texttt{WH-RNN} achieves the greatest mean cancellation depth on all
three datasets. At four channels, it requires slightly fewer FLOPs
than \texttt{WH-2D} and substantially fewer than the Transformer models.
For applications with a tighter computational budget, \texttt{WH-1D}
uses $31\%$ fewer FLOPs than \texttt{WH-RNN} at the cost of weaker
cancellation.

\textbf{FLOPs as a proxy.}
FLOP counts alone cannot predict latency or energy use. Both depend
on the hardware, memory traffic and available parallelism. For example,
a GRU processes time steps sequentially, so it may run more slowly
than its FLOP count suggests on parallel hardware. However, FLOPs count is a good measurable proxy independent from hardware and low code implementations.

\section{Conclusion}
\label{sec:conclusion}
We introduced PIM cancellation to readers outside the signal-processing
community, described classical and neural models within a common
Wiener--Hammerstein framework defined by a small set of design choices,
and compared neural models and a polynomial baseline under a common
evaluation protocol using synthetic external-PIM data, which can be produced following~\cite{10758461}.

Our results demonstrate that adding TX and RX filters to the nonlinear cores improves the cancellation
performance of both recurrent and Transformer baselines on all three
datasets. At four channels, these filters account for $62.5\%$ of
the FLOPs in \texttt{WH-RNN}. At a fixed sequence length, the
computational cost of the filters grows linearly with the number of
channels, whereas that of the recurrent and Transformer cores grows
quadratically. Consequently, the nonlinear core becomes the dominant
computational component as the number of channels increases.

The recurrent Wiener--Hammerstein model, \texttt{WH-RNN}, achieves
the greatest mean cancellation depth on all three datasets.
It suppresses PIM by $11.82$\,dB on \texttt{2TR}, $11.03$\,dB on
\texttt{4TR1EXT}, and $6.99$\,dB on \texttt{4TR3EXT}, offering a
favourable balance between cancellation performance and computational
cost. Transformer-based models achieve lower cancellation performance
at substantially higher computational cost in our experiments despite  widespread success in sequence modelling.

Overall, our results demonstrate the potential of neural networks
for PIM cancellation, particularly when their architecture reflects
the physical structure of PIM formation. The proposed open benchmark
provides a foundation for reproducible comparisons and future research
into more effective and computationally efficient cancellation methods.

\section{Limitations}
\label{sec:limitations}

Our evaluation relies entirely on synthetic external-PIM data
generated from the physics-based Volterra model of
\S\ref{sec:datasets}, since no open real-world PIM dataset is
available for direct comparison. The absolute cancellation numbers,
and possibly the relative ranking of models, may therefore differ on
measured PIM data. The generator itself follows the Wiener--Hammerstein cascade (linear propagation, a short-memory nonlinearity, linear propagation), which may favour models with the same structure. Real hardware and environments add non-idealities that our synthetic sources do not capture. A model family that already struggles with the comparatively simple synthetic nonlinearity is unlikely to do better on such data, but the ranking of the stronger models may change.

All models share one training setting (\S\ref{sec:training}) without per-model tuning, which may disadvantage some of them, in particular the Transformer models. The WH filters use ``same'' padding and therefore see the next samples, while the standalone RNN is causal; part of the gap between \texttt{RNN} and \texttt{WH-RNN} may come from this look-ahead rather than from the filters' linear memory.

The computational cost comparison
(\S\ref{sec:flops}), in contrast, is derived from the architectures
alone and does not depend on the data.

\bibliographystyle{acm}
\bibliography{references}

\appendix

\section*{Appendix}

\section{Notation}
\label{sec:notation}

Table~\ref{tab:notation-system} lists the system indices 
introduced in \S\ref{sec:pim} and \S\ref{sec:pim_modeling};
Table~\ref{tab:notation-signals} lists the per-sample scalar signals
values from \S\ref{sec:pim_modeling}; Table~\ref{tab:notation-models} lists the
batched tensor notation use for models described in \S\ref{sec:model-families}; and
Table~\ref{tab:notation-metrics} lists the evaluation-metric symbols
of \S\ref{sec:metrics}. A hat always marks a model estimate of the
unhatted quantity.

\begin{table}[ht!]
\centering
\caption{System indices.}
\label{tab:notation-system}
\setlength{\tabcolsep}{4pt}
\begin{tabularx}{\columnwidth}{@{}lX@{}}
\toprule
\textbf{Symbol} & \textbf{Meaning} \\
\midrule
$C$ & Number of transmit/receive antennas (transceivers) \\
$c \in \{1,\dots,C\}$ & Antenna (transceiver) index \\
$N_P$ & Number of external PIM sources \\
$s \in \{1,\dots,N_P\}$ & External PIM source index \\
$\ell \in \{1,2\}$ & Carrier index \\
$f_1, f_2$ & Two TX carrier frequencies ($\omega_i = 2\pi f_i$); in Eq.~\ref{eq:int_pim}, relative to the center
of transmitter frequency range. \\
$f_s$ & Sampling rate (184.32\,MHz) \\
\bottomrule
\end{tabularx}
\end{table}

\begin{table}[ht!]
\centering
\caption{Per-sample scalar notation to describe PIM formation and cancellation in  \S\ref{sec:pim_modeling}.}
\label{tab:notation-signals}
\setlength{\tabcolsep}{4pt}
\begin{tabularx}{\columnwidth}{@{}lX@{}}
\toprule
\textbf{Symbol} & \textbf{Meaning} \\
\midrule
$x_{\ell,c}[t]$ & Complex baseband signal transmitted by antenna $c$ on carrier $\ell$ \\
$\mathbf{z}[t]$ & Vector of the $C$ combined transmit signals $z_c[t]$ at time $t$ \\
$z_c[t]$ & Combined two-carrier signal entering antenna $c$'s internal nonlinearity (Eq.~\ref{eq:int_pim}) \\
$\psi_{s,\ell}[t]$ & Signal of carrier $\ell$ arriving at source $s$, summed over antennas (Eq.~\ref{eq:ext_pim}) \\
$z_s[t]$ & Combined signal arriving at external PIM source $s$ \\
$a_{s,\ell,c}$ & TX-side propagation coefficient, antenna $c$ to source $s$, carrier $\ell$ \\
$b_{s,c}$ & RX-side propagation coefficient, source $s$ to antenna $c$ \\
$y_c[t]$, $y_s[t]$ & Nonlinearity output (internal at antenna $c$; external at source $s$) \\
$\eta_c[t]$ & Aggregate additive noise/disturbance term at receive antenna $c$ \\
$\tilde{r}_{\mathrm{PIM},c}[t]$ & True (unfiltered) PIM interference received at antenna $c$ \\
$\hat{r}_{\mathrm{PIM},c}[t]$ & Model estimate of the PIM interference \\
$f_{\boldsymbol\theta}$, $\boldsymbol\theta$ & Parametric model and its parameters; $f_{\boldsymbol\theta,c}$ is its output for antenna $c$ \\
$\tau_1$, $\tau_2$ & Look-back and look-ahead of the model's input window (Eq.~\ref{eq:pim_main}) \\
$h[t]$ & Receive-band frequency filter \\
$\bar{r}_{\mathrm{PIM},c}[t]$, $\hat{\bar{r}}_{\mathrm{PIM},c}[t]$ & Filtered true/estimated interference \\
$r_{\mathrm{clean},c}[t]$ & Cleaned received signal after cancellation \\
$T$ & Number of samples in a training window, also in Table~\ref{tab:notation-models} \\
$Y(f)$, $\hat{Y}(f)$ & Fourier transforms of $\tilde{r}_{\mathrm{PIM},c}$/$\hat{r}_{\mathrm{PIM},c}$ (frequency domain; Parseval argument of \S\ref{sec:pim_modeling} only) \\
\bottomrule
\end{tabularx}
\end{table}

\begin{table}[ht!] 
\centering
\caption{Tensor notation used to describe the architectures in \S\ref{sec:model-families}.}
\label{tab:notation-models}
\setlength{\tabcolsep}{4pt}
\begin{tabularx}{\columnwidth}{@{}lX@{}}
\toprule
\textbf{Symbol} & \textbf{Meaning} \\
\midrule
$B$ & Batch size \\
$T$ & Sequence length (samples per window) \\
$\mathbf{X}\in\mathbb{R}^{B\times T\times C\times 2}$ & Batched I/Q transmit-reference tensor (stacks $z_c[t]$) \\
$\hat{\mathbf{Y}}$ & Batched PIM-estimate tensor, same shape (stacks $\hat{r}_{\mathrm{PIM},c}[t]$) \\
$\mathcal{F}_{\mathrm{tx}}$, $\mathcal{F}_{\mathrm{rx}}$ & Learnable TX/RX FIR filter modules \\
$\Phi$ & Some nonlinear core - polynomial or neural network \\
$u$, $v$ & Intermediate signals: output of $\mathcal{F}_{\mathrm{tx}}$; input to $\mathcal{F}_{\mathrm{rx}}$ \\
$L_{\mathrm{tx}}$, $L_{\mathrm{rx}}$ & TX/RX filter kernel length (taps); $=20$ throughout \\
$\kappa$ & Look-ahead of the centred filters, $\lceil (L_{\mathrm{tx}}-1)/2\rceil = 10$ samples \\
$w_{ab,c}^{\mathrm{tx}}[k]$, $w_{ab,c}^{\mathrm{rx}}[k]$ & Per-channel filter taps ($a,b\in\{1,2\}$ index the unified real $2{\times}2$ kernel of Eq.~\ref{eq:unified_conv}) \\
$k_t$ & Temporal kernel extent of the \texttt{WH-2D} core \\
$d_c$, $f_c$ & Embedding / feed-forward width of the channel-attention core \\
$d_t$, $f_t$ & Embedding / feed-forward width of the temporal-attention core \\
$n_{\mathrm{basis}}$ & Number of \texttt{WH-Poly} basis functions ($=3$) \\
$L_t$ & Half-width of the \texttt{WH-2D} window, $k_t = 2L_t+1$ \\
$\mathcal{R}$ & RNN block (single-layer GRU) applied over a sequence \\
$\Phi_{\mathrm{c}}$, $\Phi_{\mathrm{t}}$ & Channel- and temporal-attention blocks \\
$h$ & Number of attention heads ($=4$) \\
\bottomrule
\end{tabularx}
\end{table}

\begin{table}[ht!]
\centering
\caption{Evaluation metrics defined in \S\ref{sec:metrics}.}
\label{tab:notation-metrics}
\setlength{\tabcolsep}{4pt}
\begin{tabularx}{\columnwidth}{@{}lX@{}}
\toprule
\textbf{Symbol} & \textbf{Meaning} \\
\midrule
$e_c[t]$ & Residual in the receive band at antenna $c$ (Eq.~\ref{eq:residual}) \\
$\hat{S}_{e_c}[k]$ & Welch estimate of the power spectral density of $e_c[t]$ \\
$P^{\mathrm{res}}_c$, $P^{\mathrm{res}}$ & Per-antenna and antenna-averaged residual power [dB] \\
$P^{\mathrm{in}}$ & Residual power of the uncancelled baseline \\
$D$ & Cancellation depth, $D = P^{\mathrm{in}} - P^{\mathrm{res}}$ [dB] \\
$P^{\mathrm{noise}}$, $D_{\max}$ & Noise power in the receive band, and the largest achievable depth $P^{\mathrm{in}} - P^{\mathrm{noise}}$ \\
$K_{\mathrm{FFT}}$ & Welch's-method FFT window length (distinct from the filter length $L_{\mathrm{tx}}, L_{\mathrm{rx}}$) \\
$\mathcal{K}$ & Set of frequency bins inside the receive range $f_{\mathrm{PIM}}$ \\
\bottomrule
\end{tabularx}
\end{table}

\section{Inter-modulations derivation}
\label{sec:inter_deriviation}
\textbf{Single Carrier Frequency.} Consider a single real-valued carrier signal 
at angular frequency $\omega_1 = 2\pi f_1$ represented as $x(t) = A \cos(\omega_1 t)$, where $A$ is the peak amplitude. Substituting this signal into the power series~(Equation~\ref{eq:power})
and truncating at the 3rd order under the practical assumption that higher-order terms 
contribute negligibly small amplitudes yields:
\begin{align}
    y(t) &\approx a_1 A \cos(\omega_1 t) 
                + a_2 A^2 \cos^2(\omega_1 t) \nonumber \\
         &\quad + a_3 A^3 \cos^3(\omega_1 t)
\end{align}
Applying the standard trigonometric power-reduction identities, $\cos^2(\theta) = \frac{1 + \cos(2\theta)}{2}$ 
and $\cos^3(\theta) = \frac{3\cos(\theta) + \cos(3\theta)}{4}$, the expression expands to:
\begin{align}
    y(t) \approx \; & \frac{a_2 A^2}{2} 
                    + \left(a_1 A + \frac{3}{4}a_3 A^3\right)\cos(\omega_1 t) 
                    \nonumber \\
                    & + \frac{a_2 A^2}{2}\cos(2\omega_1 t) 
                    + \frac{a_3 A^3}{4}\cos(3\omega_1 t)
\end{align}
The  expansion  demonstrates that the nonlinearity 
generates new frequency components $2\omega_1$ and $3\omega_1$ 
not present in the original signal. Additionally, the amplitude of the original carrier 
$\omega_1$ is distorted by nonlinearity. While a single carrier produces harmonics at $2\omega_1$ and $3\omega_1$ 
that are well separated from the original signal, a receiver tuned to 
$\omega_1$ can simply ignore all other frequencies making filtering 
straightforward. However, as we will see in the two-frequency case, the interaction 
between multiple carriers produces new frequency components that can fall 
directly inside the receiver range, making direct filtering more challenging.

\textbf{Two Carrier Frequencies.} Now let the input consist of two distinct real-valued 
carrier frequencies with amplitudes $A_1$ and $A_2$:

\begin{equation}
    x(t) = A_1 \cos(\omega_1 t) + A_2 \cos(\omega_2 t)
\end{equation}
Substituting this into the power series, the second-order term expands as:
\begin{align}
    a_2 x^2 &= a_2 \left(A_1 \cos(\omega_1 t) 
               + A_2 \cos(\omega_2 t)\right)^2 \nonumber \\
             &= a_2 \Big( A_1^2 \cos^2(\omega_1 t) 
               + 2A_1 A_2 \cos(\omega_1 t)\cos(\omega_2 t) \nonumber \\
             &\quad + A_2^2 \cos^2(\omega_2 t) \Big)
\end{align}
Using the product-to-sum identity 
$2\cos(\alpha)\cos(\beta) = \cos(\alpha+\beta) + \cos(\alpha-\beta)$, 
the cross term becomes:
\begin{align}
    2A_1 A_2 \cos(\omega_1 t)\cos(\omega_2 t) 
        &= A_1 A_2 \cos\big((\omega_1 + \omega_2)t\big) \nonumber \\
        &+ A_1 A_2 \cos\big((\omega_1 - \omega_2)t\big)
\end{align}
This second-order interaction produces intermodulation (IM) products at the sum ($\omega_1 + \omega_2$) and difference ($\omega_1 - \omega_2$) frequencies, which typically fall far from the original carriers and can be easily filtered.

The third-order term expands as:
\begin{align}
    a_3 x^3 &= a_3 \left(A_1 \cos(\omega_1 t) + A_2 \cos(\omega_2 t)\right)^3 \nonumber \\
            &= a_3 \Big( A_1^3 \cos^3(\omega_1 t) + 3A_1^2 A_2 \cos^2(\omega_1 t)\cos(\omega_2 t) \nonumber \\
            &\quad + 3A_1 A_2^2 \cos(\omega_1 t)\cos^2(\omega_2 t) + A_2^3 \cos^3(\omega_2 t) \Big)
\end{align}
While the first and last terms yield the single-frequency third harmonics ($3\omega_1$ and $3\omega_2$), the cross terms generate critical third-order IM products. Expanding the second term using $\cos^2(\omega_1 t) = \frac{1 + \cos(2\omega_1 t)}{2}$ gives:
\begin{align}
    &3A_1^2 A_2 \cos^2(\omega_1 t)\cos(\omega_2 t) \nonumber \\
        &= 3A_1^2 A_2 
           \left(\frac{1 + \cos(2\omega_1 t)}{2}\right)
           \cos(\omega_2 t) \nonumber \\
        &= \frac{3}{2}A_1^2 A_2 \cos(\omega_2 t) \nonumber \\ 
        &\quad + \frac{3}{2}A_1^2 A_2 
           \cos(2\omega_1 t)\cos(\omega_2 t)
\end{align}
Applying the product-to-sum identity to the remaining product term yields:
{\small\begin{align}
    \frac{3}{2}A_1^2 A_2 \cos(2\omega_1 t)\cos(\omega_2 t) 
        &= \frac{3}{4}A_1^2 A_2 
           \cos\big((2\omega_1 + \omega_2)t\big) \nonumber \\
        &+ \frac{3}{4}A_1^2 A_2 
           \cos\big((2\omega_1 - \omega_2)t\big)
\end{align}}
Following an identical procedure for the $3A_1 A_2^2 \cos(\omega_1 t)
\cos^2(\omega_2 t)$ term yields symmetric products with $\omega_1$ 
and $\omega_2$ exchanged. Collecting all terms, the two-frequency 
expansion produces: fundamentals $\omega_1$ and $\omega_2$ with 
distorted amplitudes, integer multiples of the carriers known as 
harmonics ($2\omega_1$, $2\omega_2$, $3\omega_1$, $3\omega_2$), and 
intermodulation products - new frequencies produced by mixing 
between the two carriers ($\omega_1 \pm \omega_2$, $2\omega_1 \pm
\omega_2$, $2\omega_2 \pm \omega_1$).

  \textbf{Complex baseband.} The main text describes signals in complex
  baseband form, the form in which digital radios process them. A radio
  signal around a centre frequency $\omega_c$ can be written as
  $x(t) = \mathrm{Re}\{z(t)\,e^{j\omega_c t}\}$. Here the fast oscillation
  $e^{j\omega_c t}$ is the carrier, and the slowly varying complex signal
  $z(t)$, whose real and imaginary parts are the I and Q components, carries
  the information. Working in complex baseband means keeping only $z(t)$,
  which is the same as shifting all frequencies down by $\omega_c$, so that
  $\omega_c$ becomes zero frequency. Written this way, the part of the cubic
  term $a_3 x^3(t)$ that stays near $\omega_c$ is
  $\mathrm{Re}\{\tfrac{3}{4} a_3 |z(t)|^2 z(t)\, e^{j\omega_c t}\}$. In
  baseband, the third-order distortion is therefore
  $\tfrac{3}{4} a_3 |z|^2 z$, the magnitude-weighted term of
  \S\ref{sec:modeling-approaches}. With two carriers,
  $z(t) = A_1 e^{j(\omega_1-\omega_c)t} + A_2 e^{j(\omega_2-\omega_c)t}$, and
  $|z|^2 z$ contains the term
  $A_1^2 A_2\, e^{j(2\omega_1-\omega_2-\omega_c)t}$. This is the
  $2\omega_1-\omega_2$ product found above, shifted down by $\omega_c$, with
  the same amplitude $\tfrac{3}{4} a_3 A_1^2 A_2$.

To understand which of these are harmful, consider that in an FDD
system $\omega_1$ and $\omega_2$ are the two TX carrier frequencies,
both sitting within the TX frequency range.
The RX frequency range is allocated separately. In most bands it lies below the TX range, and the
  two ranges are separated by a gap $\Delta\omega$.
  The distance between a TX channel and its paired RX channel is
  between about 45 and 400~MHz, depending on the frequency
  band~\cite{carrier5g}. The two ranges are kept far enough apart not to
  overlap, but as close as practical, so that little spectrum is wasted.
  
Harmonics and second-order products land far from both ranges and are removed by filtering. Third-order products instead lie next to the carriers: $2\omega_1 - \omega_2 = \omega_1 - \delta\omega$ sits one carrier spacing $\delta\omega = \omega_2 - \omega_1$ below $\omega_1$, and $2\omega_2 - \omega_1$ one spacing above $\omega_2$. When $\delta\omega$ is larger than the distance from $\omega_1$ to the RX range, $2\omega_1 - \omega_2$ lands inside the RX range, and higher odd orders such as $3\omega_1 - 2\omega_2 = \omega_1 - 2\delta\omega$ follow at further multiples of $\delta\omega$. In our dataset, carriers at 1820 and 1865\,MHz put $2\omega_1-\omega_2$ at 1775\,MHz and $3\omega_1-2\omega_2$ at 1730\,MHz, both inside the RX range (Figure~\ref{fig:pim_spectrum}).

Finally, this problem scales severely with system complexity. With
$N$ carrier frequencies, the number of 3rd order IM products grows
as $O(N^3)$ when the three-carrier products $\omega_i+\omega_j-\omega_k$ are counted, rapidly filling the RX frequency range. Similarly, in 
a multichannel transceiver, signals from different antennas combine
at each external source. The nonlinear response therefore includes
cross-products between antenna signals, even when the antennas use
the same carrier frequencies.

\section{Convolutional Layers on Quadrature Signals}
\label{app:conv_quadrature}

\S\ref{sec:modeling-approaches} adopts a real-valued (flattened)
representation for our deep-learning models rather than complex arithmetic.
A natural concern with this choice is whether flattening a complex 
signal into two real channels discards the coupling between its real and
imaginary parts. We show here that it does not, a real-valued convolution with
full connectivity between the two channels is at least as expressive as a
complex convolution, at identical compute and twice the parameters. We
establish this by writing a single unified real-valued formulation and
showing that complex convolution and a cheaper channel-independent alternative are both special cases of it.

Throughout, kernel size is $V$ with weights $w$, output length is $M$, and the
quadrature signal is $x[t] = i[t] + j\,q[t]$, with in-phase component $i[t]$
and quadrature component $q[t]$.

\subsection{A unified real-valued formulation}
Any linear operation mapping the two real channels $(i[t], q[t])$ to two real
output channels $(y_{\mathrm{re}}[t], y_{\mathrm{im}}[t])$ through a
length-$V$ filter can be written as
\begin{equation}
\begin{bmatrix} y_{\mathrm{re}}[t] \\ y_{\mathrm{im}}[t] \end{bmatrix}
= \sum_{k=0}^{V-1}
\begin{bmatrix} w_{11}[k] & w_{12}[k] \\ w_{21}[k] & w_{22}[k] \end{bmatrix}
\begin{bmatrix} i[t-k] \\ q[t-k] \end{bmatrix}.
\label{eq:unified_conv}
\end{equation}
The four coefficient sequences $w_{11}, w_{12}, w_{21}, w_{22}$ fully
determine how the two channels mix at every tap. 
Below we compare three modifications and provide their characteristics.

\subsection{Complex convolution}
A direct complex-valued convolution uses a single complex kernel
$w[k] = a[k] + j\,b[k]$ applied via $y[t] = \sum_k w[k]\,x[t-k]$.
Expanding this multiplication into real and imaginary parts shows it is the
special case of Equation~\ref{eq:unified_conv} with
$w_{11}[k] = w_{22}[k] = a[k]$ and $w_{21}[k] = -w_{12}[k] = b[k]$:
\begin{align*}
\mathrm{Re}\big(y[t]\big) &= \sum_{k=0}^{V-1}
   \big( a[k]\,i[t-k] - b[k]\,q[t-k] \big), \\
\mathrm{Im}\big(y[t]\big) &= \sum_{k=0}^{V-1}
   \big( b[k]\,i[t-k] + a[k]\,q[t-k] \big).
\end{align*}
Only two independent real sequences, $a$ and $b$, govern all four
entries of the mixing kernel; the off-diagonal structure is fixed to a
rotation. \textbf{Parameters}: $2V$. FLOPs for $M$ outputs: $4VM$ multiplications,
$(4V-2)M$ additions, $(8V-2)M$ total.

\subsection{Real valued convolution  (\texttt{groups=1})}
Letting all four values
$w_{11}, w_{12}, w_{21}, w_{22}$ vary independently recovers
Equation~\ref{eq:unified_conv} in full:
\begin{align*}
y_{\mathrm{re}}[t] &= \sum_{k=0}^{V-1}
   \big( w_{11}[k]\,i[t-k] + w_{12}[k]\,q[t-k] \big), \\
y_{\mathrm{im}}[t] &= \sum_{k=0}^{V-1}
   \big( w_{21}[k]\,i[t-k] + w_{22}[k]\,q[t-k] \big).
\end{align*}
Because the complex convolution is the special case $w_{21}=-w_{12}$, $w_{22}=w_{11}$ of
this same kernel, the unconstrained kernel is by construction at least as expressive,
every function a complex convolution can represent is representable here,
plus arbitrary $2\times 2$ mixing beyond a fixed rotation. \textbf{Parameters}:
$4V$. FLOPs for $M$ outputs: $4VM$ multiplications, $(4V-2)M$ additions,
$(8V-2)M$ total, identical to the complex convolution, since the extra parameters change
which values the kernel can take, not how many multiply-adds are performed
per output.

\subsection{Block-diagonal convolution (\texttt{groups=2})}
The opposite constraint, zeroing the off-diagonal terms
$w_{12}[k] = w_{21}[k] = 0$, removes cross-channel mixing entirely and
processes $i[t]$ and $q[t]$ independently:
\begin{align*}
y_{\mathrm{re}}[t] &= \sum_{k=0}^{V-1} w_{11}[k]\,i[t-k], \\
y_{\mathrm{im}}[t] &= \sum_{k=0}^{V-1} w_{22}[k]\,q[t-k].
\end{align*}
\textbf{Parameters:} $2V$. FLOPs for $M$ outputs: $2VM$ multiplications,
$(2V-2)M$ additions, $(4V-2)M$ total, half the cost of the other two
variants, but at the price of discarding phase coupling altogether.


\begin{table}[ht!]
\centering
\caption{Convolution variants on quadrature signals, viewed as
constraints on the unified $2\times 2$ kernel of
Equation~\ref{eq:unified_conv}. Phase modeling refers to the
presence of cross-terms between the in-phase and quadrature
components.}
\label{tab:conv_quadrature}

\footnotesize
\setlength{\tabcolsep}{3pt}
\renewcommand{\arraystretch}{1.3}

\begin{tabular*}{\columnwidth}
    {@{\extracolsep{\fill}}lccc@{}}
\toprule
& \textbf{Complex}
& \textbf{Unconstrained}
& \textbf{Block-diagonal} \\
\midrule
Constraint
& Rotation
& \texttt{groups=1}
& \texttt{groups=2} \\
Params
& $2V$
& $4V$
& $2V$ \\
FLOPs
& $(8V{-}2)M$
& $(8V{-}2)M$
& $(4V{-}2)M$ \\
Phase
& $\checkmark$
& $\checkmark$
& $\times$ \\
\bottomrule
\end{tabular*}
\end{table}

\noindent\textbf{Key observations.} Framing the three variants as constraints
on a single kernel makes the trade-off explicit, moving from the
block-diagonal kernel to the unconstrained one doubles the FLOP count to gain
cross-channel phase coupling, while moving from the unconstrained kernel to
the complex-rotation kernel halves the parameter count at no compute cost. 

We use the unconstrained kernel (\texttt{groups=1}) for all filters, which keeps the filters and all neural cores in real-valued arithmetic (only the \texttt{WH-Poly} core works on complex samples) and avoids casting to and from
complex types, since our MLP layers operate on real-valued inputs.
\section{Artificial Data Generation}
\label{subsec:artificial_data_generation}

Synthetic datasets were generated using the physics-based external passive intermodulation (PIM) simulation framework introduced in our previous work~\cite{10758461, 11476793, 11003912}. The framework models the propagation of the transmitted signals from the antenna array to spatially distributed nonlinear sources, the generation of intermodulation products at these sources, and the subsequent propagation of the generated PIM signals back to the receiving channels. Each antenna transmits its own independent data stream, so every source receives a channel-weighted sum of independent signals.

The nonlinear response of each PIM source was represented by the third-order Volterra model previously considered in \cite{11097886, 11579973, 11592437}. For the $s$-th PIM source, the generated signal was defined as
\begin{equation}
    \phi_t[\tau_1,\tau_2,\tau_3]
    =
    z_s[t-\tau_1]
    z_s[t-\tau_2]
    z_s^{*}[t-\tau_3],
    \label{eq:volterra_basis_function}
\end{equation}

\begin{equation}
    y_s[t]
    =
    \sum_{\tau_1}
    \sum_{\tau_2}
    \sum_{\tau_3}
    h^{(s)}_{\tau_1,\tau_2,\tau_3}
    \phi_t[\tau_1,\tau_2,\tau_3].
    \label{eq:dataset_volterra_model}
\end{equation}
where $\phi_t[\tau_1,\tau_2,\tau_3]$ denotes the third-order Volterra basis function of the signal $z_s[t]$ arriving at source $s$ (\S\ref{sec:pim}) and $h^{(s)}_{\tau_1,\tau_2,\tau_3}\in\mathbb{C}$ is the corresponding complex-valued kernel coefficient. The delay indices of all three Volterra modes were restricted to $\tau_1,\tau_2,\tau_3\in\{-1,0,1\}$.
Consequently, each nonlinear source was described by
$3^3=27$ kernel coefficients. Each coefficient was generated independently as a random complex-valued variable.

For all considered datasets, the PIM signals were normalized such that the PIM level averaged over the receiving channels was equal to $15$~dB above the noise floor, as demonstrated in Figure~\ref{fig:pim_spectrum_psd}.
Three array and source configurations were used:
\begin{itemize}
    \item The first configuration (\texttt{2TR}) comprised a $2$TR system with $N_P=2$ PIM sources located at
$\mathbf{p}_1=(0.5,0,0.5)^{\mathrm{T}}\,\mathrm{m}$ and
$\mathbf{p}_2=(-0.5,0,0.5)^{\mathrm{T}}\,\mathrm{m}$.
    \item The second configuration (\texttt{4TR1EXT}) comprised a $4$TR system with $N_P=1$ source located at $\mathbf{p}_1=(0.5,0,0.5)^{\mathrm{T}}\,\mathrm{m}$.
    \item The third configuration (\texttt{4TR3EXT}) comprised a $4$TR system with $N_P=3$ sources located at $\mathbf{p}_1=(0,0,0.5)^{\mathrm{T}}\,\mathrm{m}$,
$\mathbf{p}_2=(0.5,0,0.5)^{\mathrm{T}}\,\mathrm{m}$, and
$\mathbf{p}_3=(-0.5,0,0.5)^{\mathrm{T}}\,\mathrm{m}$.
\end{itemize}
All source coordinates were specified relative to the center of the antenna array.

\section{Model Implementation Details}
\label{app:model_details}

This appendix gives the technical specification of the models
introduced in \S\ref{sec:model-families}. Tensor layouts, parameter
counts and FLOPs of the same blocks are given in
Appendix~\ref{sec:flops}.

\begin{figure*}[tp]
  \centering
  \includegraphics[width=\textwidth]{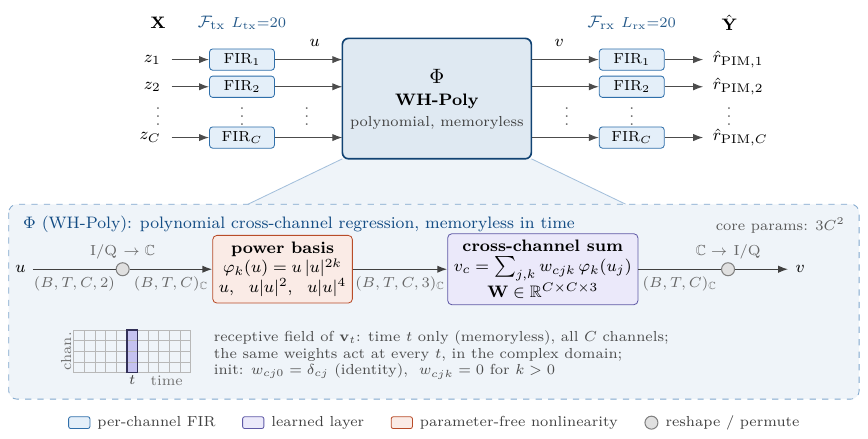}
  \caption{\texttt{WH-Poly}. The core expands each filtered sample $u_j$ into the power basis $u_j$, $u_j|u_j|^2$, $u_j|u_j|^4$ and forms each output $v_c$ as a real-weighted sum over all antennas and basis functions. It is memoryless: all memory comes from the filters.}
  \label{fig:scheme_wh_poly}
\end{figure*}

\begin{figure*}[tp]
  \centering
  \includegraphics[width=\textwidth]{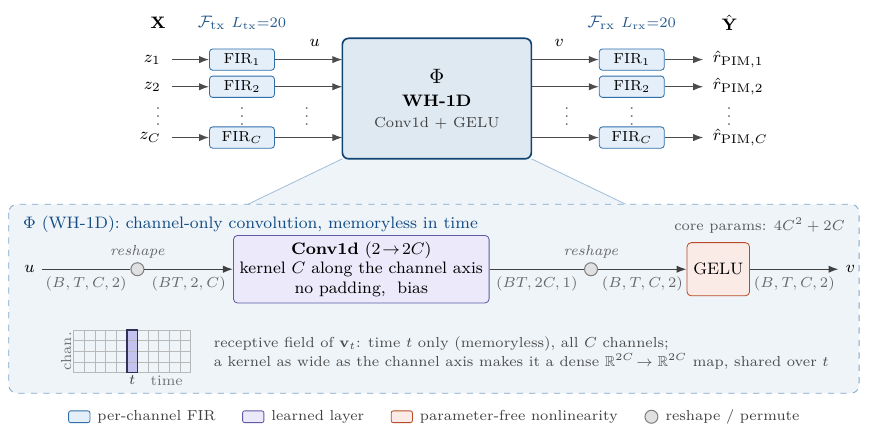}
  \caption{\texttt{WH-1D}. At every time step, a convolution whose kernel spans all $C$ channels maps the $2C$ filtered I/Q values to $2C$ outputs, which pass through GELU. The core is memoryless: all memory comes from the filters.}
  \label{fig:scheme_wh_1d}
\end{figure*}

\begin{figure*}[tp]
  \centering
  \includegraphics[width=\textwidth]{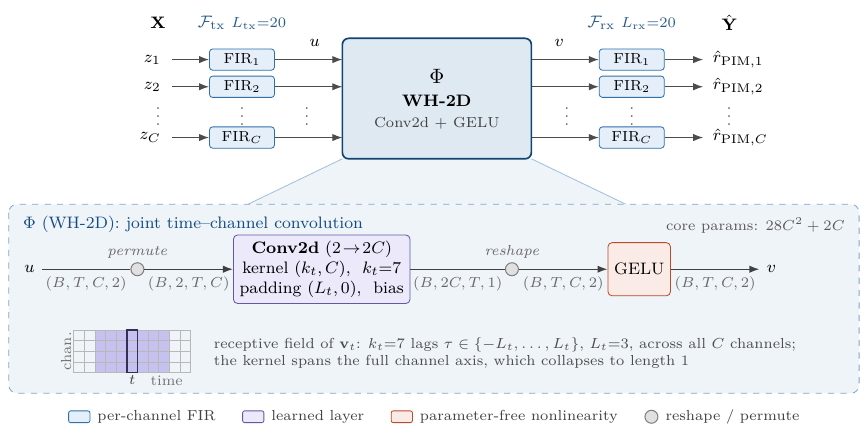}
  \caption{\texttt{WH-2D}. A two-dimensional convolution with a kernel of $k_t=7$ time steps by all $C$ channels, followed by GELU: each core output depends on all channels at the times $t-3,\dots,t+3$.}
  \label{fig:scheme_wh_2d}
\end{figure*}

\begin{figure*}[tp]
  \centering
  \includegraphics[width=\textwidth]{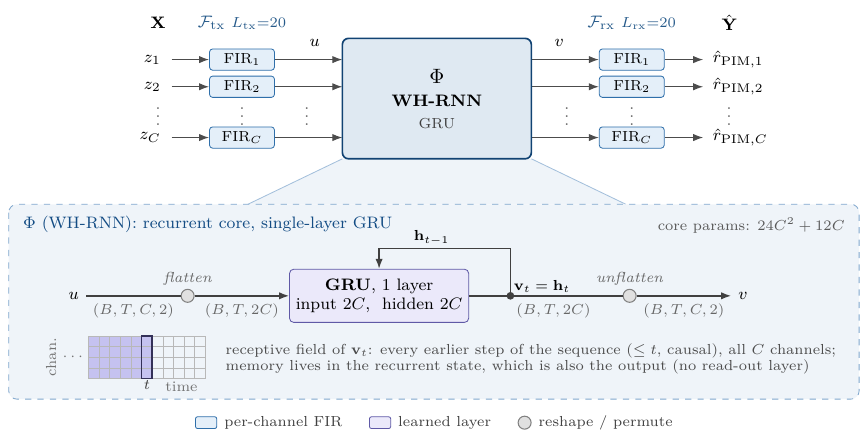}
  \caption{\texttt{WH-RNN}. A single-layer GRU runs over the flattened $2C$-dimensional I/Q vector, and its hidden state, of the same width, is the core output. The core is causal: its output at time $t$ depends on all earlier samples of the window.}
  \label{fig:scheme_wh_rnn}
\end{figure*}

\begin{figure*}[tp]
  \centering
  \includegraphics[width=\textwidth]{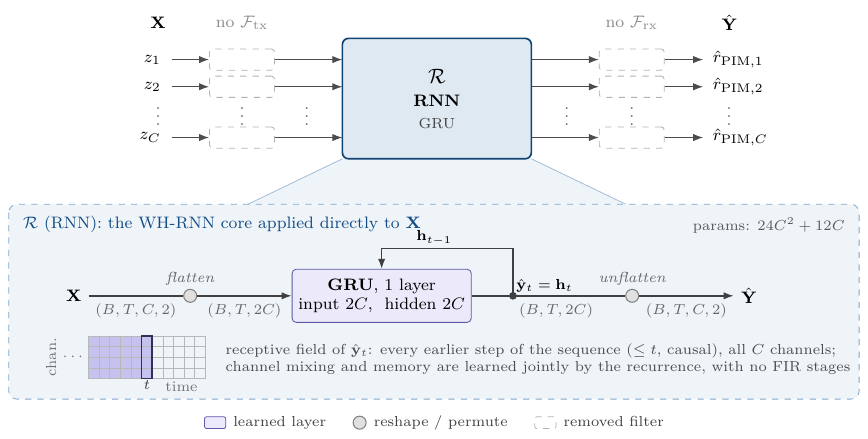}
  \caption{Standalone \texttt{RNN}: the \texttt{WH-RNN} core of Figure~\ref{fig:scheme_wh_rnn} applied directly to $\mathbf{X}$, without the filters (dashed boxes). The GRU alone must learn the channel mixing and the memory.}
  \label{fig:scheme_rnn}
\end{figure*}

\begin{figure*}[tp]
  \centering
  \includegraphics[width=\textwidth]{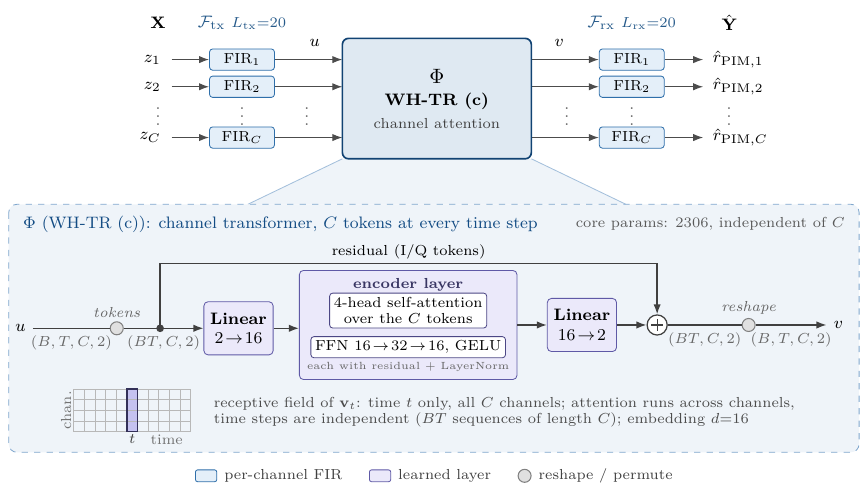}
  \caption{\texttt{WH-TR(c)}. At every time step, the $C$ antennas form a sequence of $C$ tokens: each I/Q pair is embedded to $d_c=16$, processed by one encoder layer that attends across the antennas, and projected back to I/Q, with a residual connection. Time steps are processed independently, so the core is memoryless.}
  \label{fig:scheme_wh_tr_c}
\end{figure*}

\begin{figure*}[tp]
  \centering
  \includegraphics[width=\textwidth]{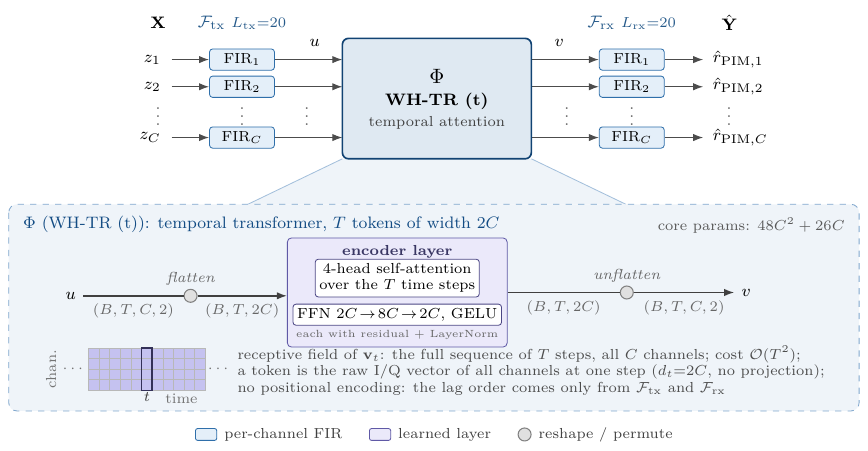}
  \caption{\texttt{WH-TR(t)}. The $2C$ I/Q values of each time step form one token, and one encoder layer attends over the $T$ tokens of the window. Without a positional encoding, the core sees the whole window but not the order of its samples, which only the filters provide.}
  \label{fig:scheme_wh_tr_t}
\end{figure*}

\begin{figure*}[tp]
  \centering
  \includegraphics[width=\textwidth]{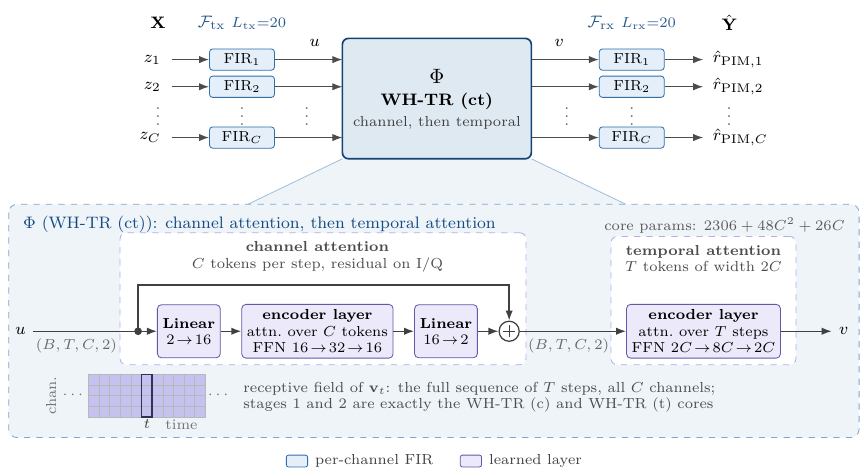}
  \caption{\texttt{WH-TR(ct)}. The channel-attention core of Figure~\ref{fig:scheme_wh_tr_c} followed by the temporal-attention core of Figure~\ref{fig:scheme_wh_tr_t}: $\Phi=\Phi_{\mathrm{t}}\circ\Phi_{\mathrm{c}}$.}
  \label{fig:scheme_wh_tr_ct}
\end{figure*}

\begin{figure*}[tp]
  \centering
  \includegraphics[width=\textwidth]{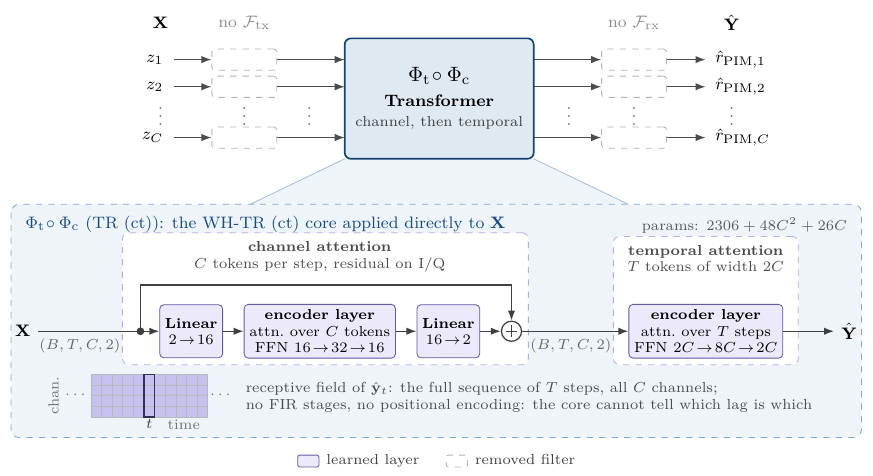}
  \caption{Standalone \texttt{TR(ct)} (``Transformer'' in Figure~\ref{fig:flops_combined}): the \texttt{WH-TR(ct)} core applied directly to $\mathbf{X}$, without the filters (dashed boxes). With neither filters nor a positional encoding, the model cannot tell which lag is which.}
  \label{fig:scheme_tr_ct}
\end{figure*}

Figure~\ref{fig:scheme_filters} shows the filters shared by all \texttt{WH} models, and Figures~\ref{fig:scheme_wh_poly}--\ref{fig:scheme_tr_ct} show the nine benchmarked models in a common layout. The upper row of each model figure is the template of Equation~\ref{eq:wh_structure}: one lane per antenna carries $z_c$ through $\mathcal{F}_{\mathrm{tx}}$, the core and $\mathcal{F}_{\mathrm{rx}}$ to the estimate $\hat{r}_{\mathrm{PIM},c}$. The filters (blue) act on each lane separately, while the core spans all lanes; in the two standalone models the filter boxes are dashed. The lower row expands the core and gives the tensor shape on every edge: learned layers are purple, parameter-free nonlinearities are orange, and grey dots mark reshapes. The grid at its lower left marks the inputs (columns: time, rows: channels) on which the core output at time $t$ depends, and the parameter count of the core is given at its upper right.

\subsection{Filters}
\label{app:model_filters}
Fix a transceiver $c$ and write its complex-valued I/Q signal as in Appendix~\ref{app:conv_quadrature},
$z_c[t] = i_c[t] + j\,q_c[t]$.
Each TX/RX stage is a real filter of the unified form
\eqref{eq:unified_conv}, with filter length $V$, and we adopt the variant
with parameter (\texttt{groups}=1).
For the transmit side, $V = L_{\mathrm{tx}}$ and the equations are as follows:
\begin{align}
  u_{\mathrm{re},c}[t]
  &=
  \sum_{k=0}^{L_{\mathrm{tx}}-1}
  \bigl(
    w_{11,c}^{\mathrm{tx}}[k]\,i_c[t+\kappa-k]
    \nonumber \\ &\qquad
    +
    w_{12,c}^{\mathrm{tx}}[k]\,q_c[t+\kappa-k]
  \bigr),
  \label{eq:tx_fir_re}
  \\
  u_{\mathrm{im},c}[t]
  &=
  \sum_{k=0}^{L_{\mathrm{tx}}-1}
  \bigl(
    w_{21,c}^{\mathrm{tx}}[k]\,i_c[t+\kappa-k]
    \nonumber \\ &\qquad
    +
    w_{22,c}^{\mathrm{tx}}[k]\,q_c[t+\kappa-k]
  \bigr).
  \label{eq:tx_fir_im}
\end{align}
Here $\kappa = \lceil (L_{\mathrm{tx}}-1)/2\rceil$: the taps are centred on $t$ (\texttt{padding='same'}), so for $L_{\mathrm{tx}}=20$ ($\kappa=10$) each output depends on $i_c$ and $q_c$ from $t-9$ to $t+10$. This is possible in a canceller because the transmit samples are known before they are sent. Up to this shift by $\kappa$, the filter has the unified form of Equation~\ref{eq:unified_conv}.

\begin{figure}[ht!]
  \centering
  \includegraphics[width=\columnwidth]{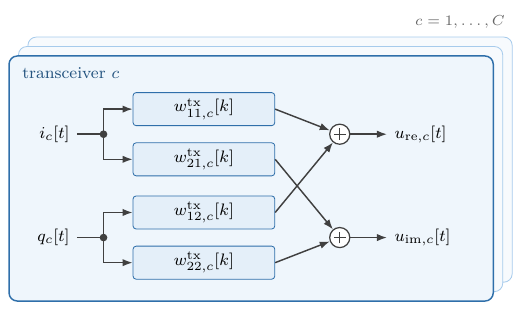}
  \caption{The TX filter $\mathcal{F}_{\mathrm{tx}}$ of antenna $c$, shared by all \texttt{WH} models. Four real FIR filters with $L_{\mathrm{tx}}=20$ taps form the real $2{\times}2$ kernel of Equations~\ref{eq:tx_fir_re} and~\ref{eq:tx_fir_im}, which maps $(i_c,q_c)$ to $(u_{\mathrm{re},c},u_{\mathrm{im},c})$. The stacked boxes are the $C$ antennas: each has its own filters, so $\mathcal{F}_{\mathrm{tx}}$ never mixes antennas. $\mathcal{F}_{\mathrm{rx}}$ has the same structure, with its own taps, and maps $(v_{\mathrm{re},c},v_{\mathrm{im},c})$ to the estimate $\hat{r}_{\mathrm{PIM},c}$.}
  \label{fig:scheme_filters}
\end{figure}

The receive-side module $\mathcal{F}_{\mathrm{rx}}$ has the same form,
with its own filter length $V = L_{\mathrm{rx}}$ and its own weights
$w_{ab,c}^{\mathrm{rx}}[k]$, applied to the core's outputs
$(v_{\mathrm{re},c}[t], v_{\mathrm{im},c}[t])$ in place of
$(i_c[t], q_c[t])$.
Each channel has its own independent weights, all learned end-to-end.
In our experiments we set
$L_{\mathrm{tx}} = L_{\mathrm{rx}} = 20$.
Filter implementation and parameter count are given
in \S\ref{sec:flops_filters}, and Figure~\ref{fig:scheme_filters} shows the filter of one antenna.

\subsection{Polynomial core (\texttt{WH-Poly})}
The core expands each filtered complex sample $u_j$, the output of $\mathcal{F}_{\mathrm{tx}}$ for antenna $j$, into a power basis
\begin{equation}
  \varphi_k(u_j)
  =
  u_j\,|u_j|^{2k},
  \qquad
  k\in\{0,1,2\},
\end{equation}
(i.e.\ $u$, $u|u|^2$, $u|u|^4$)
and forms a linear combination across basis functions and input
channels:
\begin{equation}
  v_c
  =
  \sum_{j=1}^{C}
  \sum_{k=0}^{2}
  w_{cjk}\,
  \varphi_k(u_j),
  \qquad
  c=1,\dots,C,
\end{equation}
with learnable real weights $w_{cjk}$ of shape $(C,C,3)$, applied in the
complex domain. The linear slice $w_{cj0}$ is initialized as the identity
and higher-order slices as zero.
Figure~\ref{fig:scheme_wh_poly} shows the core.

\subsection{Convolutional cores (\texttt{WH-1D}, \texttt{WH-2D})}
Both cores follow the channel-mixing convolution idea
of~\cite{li2025neuralnetworkbasedframework}; the architecture is our own: dense convolutions instead of the depthwise-separable, dilated convolutions of~\cite{li2025neuralnetworkbasedframework}. In \texttt{WH-1D}, at each time step $t$ a convolution with
kernel width $C$ mixes the I/Q values across all channels, followed by
a pointwise GELU, before the result is passed into
$\mathcal{F}_{\mathrm{rx}}$. \texttt{WH-2D} uses a kernel spanning
all $C$ channels and $k_t = 7$ time steps, followed by GELU; same-length
padding keeps the output length equal to $T$. Both cores preserve the
tensor shape $(B,T,C,2)$. Exact layer specifications and tensor layouts
are given in \S\ref{sec:flops_cores}.
Figures~\ref{fig:scheme_wh_1d} and~\ref{fig:scheme_wh_2d} show the two cores.

\subsection{RNN block}
Given a stream $u_c[t] = u_{\mathrm{re},c}[t] + j\,u_{\mathrm{im},c}[t]$
for $c=1,\dots,C$, the $C$ channels are flattened at every time index
into a single real vector $\mathbf{u}_t \in \mathbb{R}^{2C}$ by
interleaving I and Q components, and processed by a single-layer GRU
whose hidden state has dimension $2C$, matching the flattened
input/output width so no additional projection is required:
\begin{equation}
  \mathbf{v}_t = \mathrm{GRU}_{2C}(\mathbf{u}_t, \mathbf{h}_{t-1}).
\end{equation}
$\mathbf{v}_t$ is un-flattened back into per-channel I/Q pairs
$(v_{\mathrm{re},c}[t], v_{\mathrm{im},c}[t])$.
Figure~\ref{fig:scheme_wh_rnn} shows \texttt{WH-RNN}. The standalone \texttt{RNN} applies the same block directly to $\mathbf{X}$, without the filters (Figure~\ref{fig:scheme_rnn}).

\subsection{Transformer blocks}
\label{app:model_transformer}
Both $\Phi_{\mathrm{c}}$ and $\Phi_{\mathrm{t}}$ use one standard
PyTorch \texttt{nn.TransformerEncoderLayer} with its default
post-norm configuration and the activation set to GELU (the PyTorch default is ReLU): a multi-head self-attention sublayer followed
by a position-wise feed-forward MLP with two fully connected layers
and a GELU activation,
\begin{equation}
  \mathrm{MLP}(\mathbf{h}) = \mathbf{W}_2\,\mathrm{GELU}(\mathbf{W}_1\mathbf{h} + \mathbf{b}_1) + \mathbf{b}_2,
\end{equation}
applied independently to every element of the input sequence. Each
sublayer is wrapped in a residual connection followed by layer
normalization. Self-attention is the only operation that mixes
information between sequence elements; the MLP adds element-wise
nonlinearity and capacity.

\textbf{$\Phi_{\mathrm{c}}$.} At each time index, the $C$ transceiver
I/Q pairs are treated as a sequence of length $C$. Each I/Q pair
is projected from $\mathbb{R}^{2}$ to an embedding of
dimension $d_c=16$ by a linear layer, processed by one encoder layer
(4 heads, MLP hidden width $f_c = 2d_c = 32$), and projected back to
I/Q by a second linear layer with a residual connection. The $T$ time
indices are folded into the batch dimension and processed
independently.

\textbf{$\Phi_{\mathrm{t}}$.} The I/Q values of all $C$ channels at one
time step are stacked into a single vector of size $2C$, and the $T$
such vectors are treated as a sequence of length $T$. No input/output
projection is used, so the embedding width is $d_t = 2C$. One encoder layer (4 heads, MLP hidden
width $f_t = 4d_t = 8C$) attends along the temporal axis.

\textbf{Temporal order.} Neither block uses a positional encoding or
an attention mask. Without a positional encoding, self-attention does
not depend on the order of its input sequence: $\Phi_{\mathrm{t}}$ can
combine samples from the whole window, past and future, but cannot
tell which sample lies at which delay. Ordered temporal memory is
therefore available to the Transformer models only through the
surrounding FIR filters $\mathcal{F}_{\mathrm{tx}}$ and
$\mathcal{F}_{\mathrm{rx}}$ in the \texttt{WH-TR} variants; the
standalone Transformer baseline, \texttt{TR(ct)}, has no such mechanism.

Figures~\ref{fig:scheme_wh_tr_c}, \ref{fig:scheme_wh_tr_t} and~\ref{fig:scheme_wh_tr_ct} show the cores of \texttt{WH-TR(c)}, \texttt{WH-TR(t)} and \texttt{WH-TR(ct)}, and Figure~\ref{fig:scheme_tr_ct} shows \texttt{TR(ct)}, which applies $\Phi_{\mathrm{t}}\circ\Phi_{\mathrm{c}}$ directly to $\mathbf{X}$.

\section{Computational Complexity}
\label{sec:flops}

We give analytical FLOPs\footnote{We count each real multiplication and each real addition as one FLOP, so a real multiply--accumulate costs 2 FLOPs; 
this matches the convention used by \texttt{torch.utils.flop\_counter}. We count only matmul/convolution-dominated terms (linear layers, convolutions, self-attention); elementwise nonlinearities (GELU, magnitude, integer powers, softmax) contribute $\mathcal{O}(T)$ or $\mathcal{O}(TC)$ terms with small constants that are sub-dominant for every model here and are omitted for clarity. For complex-valued tensors, used only in the \texttt{WH-Poly} core, the counter counts a complex multiply--accumulate as 2 FLOPs; see the \texttt{WH-Poly} paragraph below.} counts for the WH-family models and the two neural baselines (RNN, TR (ct)) of \S\ref{sec:modeling-approaches} (Table~\ref{tab:models}), as functions of the input length $T$ (samples) and the number of channels $C$ (\texttt{n\_channels} in the implementation; $C=2$ and $C=4$ for the 2TR and 4TR datasets respectively). 
All counts are for one sequence ($B=1$); they scale linearly with the batch size (Section~\ref{sec:flops_batch}).

Every WH-family model in Table~\ref{tab:models} shares the same two-stage \emph{filter} structure around a model-specific \emph{core} that implements the nonlinearity (\S\ref{sec:modeling-approaches}), so we give the filters' cost once and reuse it below.

\subsection{Filters}
\label{sec:flops_filters}
Each of the $C$ channels is filtered independently by its own transmit (TX) and receive (RX) finite-impulse-response filter: a real-valued $2{\to}2$ (I/Q in, I/Q out) convolution with kernel size $L_{\mathrm{tx}}$ (resp.\ $L_{\mathrm{rx}}$) and ``same'' padding, so the output length is $T$. Each of the $T$ output steps costs $C_{\mathrm{out}} C_{\mathrm{in}} L = 4L$ multiply-accumulates, or $8L$ FLOPs per step. Over $T$ steps and $C$ channels, the two banks together cost
\begin{equation}
F_{\mathrm{filt}}(T, C) = 8\,C\,T\,(L_{\mathrm{tx}} + L_{\mathrm{rx}}).
\label{eq:flops_filters}
\end{equation}
In this paper $L_{\mathrm{tx}} = L_{\mathrm{rx}} = 20$.

In our implementation, each filter is implemented as a bias-free PyTorch layer
$\operatorname{Conv1d}_{2\to 2}(L_{\mathrm{tx}};\,\mathrm{padding:same})$
along time, so the sequence length $T$ is preserved. Per-channel
parameter count for both banks together is $4(L_{\mathrm{tx}}+L_{\mathrm{rx}})$ (cf.\ Table~\ref{tab:conv_quadrature});
FLOPs match a complex convolution of the same length.

\subsection{Core nonlinearity blocks}
\label{sec:flops_cores}

\textbf{Polynomial core (WH-Poly).} A per-channel-pair memoryless polynomial in $|u|$: the $n_{\mathrm{basis}}$ terms $u, u|u|^2, u|u|^4$ per channel are combined by a learned $C\times C\times n_{\mathrm{basis}}$ real weight, equivalent to a dense $(Cn_{\mathrm{basis}})\!\to\!C$ map applied at every time step:
\begin{equation}
F_{\mathrm{poly}}(T, C) = 2\,n_{\mathrm{basis}}\,C^2\,T, \qquad n_{\mathrm{basis}} = 3.
\end{equation}
This count follows \texttt{torch.utils.flop\_counter}, which counts each complex multiply--accumulate as 2 FLOPs. In real arithmetic, a real weight times a complex sample costs 2 real multiplications and 2 real additions, so the cost is $4\,n_{\mathrm{basis}}\,C^2\,T = 12\,C^2 T$. At $C=16$, \texttt{WH-Poly} then costs 8\,192 instead of 6\,656 FLOPs per sample: slightly more than \texttt{WH-1D} (7\,168), still far below \texttt{WH-RNN} (17\,408), and still dominated by its filters, so the conclusions of \S\ref{sec:results} hold.

\textbf{WH-1D.} A $\mathrm{Conv1d}(2 \!\to\! 2C,\,\mathrm{kernel}{=}C)$ with no padding along the channel axis, applied at every time step, is a dense $2C\!\to\!2C$ map:
\begin{equation}
F_{\mathrm{1D}}(T, C) = 8\,C^2\,T.
\end{equation}
Writing the filtered I/Q at time $t$ as $i_{t,c}, q_{t,c}$ for
$c=1,\dots,C$ and stacking them into $\mathbf{u}_t \in \mathbb{R}^{2C}$
by interleaving I and Q components, the tensor layout in the core is
\begin{align}
  (B,T,C,2)
  &\longmapsto
  (BT,\,2,\,C) \nonumber\\
  &\xrightarrow{\;\texttt{Conv1d}\;}
  (BT,\,2C,\,1) \nonumber\\
  &\longmapsto
  (B,T,C,2),
\end{align}
so batch size $B$ and sequence length $T$ are unchanged throughout.
In our implementation, $\Phi$ is a single
\texttt{Conv1d}$(2\!\to\!2C,\; \mathrm{kernel}=C,\; \mathrm{bias}=\mathrm{True})$
with default PyTorch initialization.

\textbf{WH-2D.} The same channel mixing, widened with a length-$k_t$ (``same''-padded) window in time:
\begin{equation}
F_{\mathrm{2D}}(T, C) = 8\,k_t\,C^2\,T, \qquad k_t = 7.
\end{equation}
Concretely, writing $k_t=2L_t+1$ for the (odd) temporal extent
($L_t=3$ by default), at each output time $t$ the core reads a local
patch of $k_t \times C$ input I/Q pairs spanning lags
$\tau\in\{-L_t,\dots,L_t\}$ and all transceivers, and maps it to an
output slice of the same shape $(C,2)$; the full-width kernel along
the channel axis collapses that dimension to length~$1$ inside the
convolution, and the tensor layout is
\begin{align}
  (B,T,C,2)
  &\longmapsto
  (B,\,2,\,T,\,C) \nonumber\\
  &\xrightarrow{\;\texttt{Conv2d}\;}
  (B,\,2C,\,T,\,1) \nonumber\\
  &\longmapsto
  (B,T,C,2).
\end{align}

In our implementation, the patch operator is a
\texttt{Conv2d}$(2\!\to\!2C,\; \mathrm{kernel}=(k_t,C),\;
\mathrm{padding}=(L_t,0),\; \mathrm{bias}=\mathrm{True})$
with default PyTorch initialization.

\textbf{RNN.} A single-layer GRU with input size and hidden size both $2C$ (all channels and I/Q mixed jointly at every step). A GRU with input size $I$ and hidden size $H$ costs $3H(I{+}H)$ multiply-accumulates per step (three gates):
\begin{equation}
F_{\mathrm{gru}}(T, C) = 6\,T\,H\,(I+H) \Big|_{I=H=2C} = 48\,C^2\,T.
\end{equation}
The standalone \textbf{RNN} baseline of Table~\ref{tab:models} is $F_{\mathrm{gru}}$ alone (no filters); \textbf{WH-RNN} is $F_{\mathrm{filt}} + F_{\mathrm{gru}}$.
The $C$ channels are flattened at every time index into a single real
vector $\mathbf{u}_t \in \mathbb{R}^{2C}$ by interleaving I and Q
components, and the hidden-state width matches this flattened
input/output width, so no additional projection is required; the
tensor layout is
\begin{align}
  (B,T,C,2)
  &\longmapsto
  (B,T,2C) \nonumber\\
  &\xrightarrow{\;\mathrm{GRU}_{2C}\;}
  (B,T,2C) \nonumber\\
  &\longmapsto
  (B,T,C,2).
\end{align}

\textbf{WH-TR~(c).} One Transformer encoder layer (width $d_c$, feed-forward width $f_c$) attends over the $C$ channels independently at every one of the $T$ time steps, wrapped by an $\mathrm{I/Q}\!\to\!d_c$ input projection and its inverse. For one encoder layer applied to $n$ independent length-$S$ sequences,
\begin{equation}
F_{\mathrm{TF}}(n, S, d, f) = n\,S\,\big(8d^2 + 4Sd + 4df\big)
\label{eq:flops_tf_layer}
\end{equation}
(query/key/value/output projections, the two attention matmuls, and the 2-layer feed-forward network; independent of the number of heads, which only reshapes the same matmuls). With $n{=}T$ sequences of length $S{=}C$,
\begin{equation}
F_{\mathrm{ctr}}(T, C) = F_{\mathrm{TF}}(T, C, d_c, f_c) + 8\,T\,C\,d_c,
\end{equation}
where the last term is the two $2 \!\leftrightarrow\! d_c$ projections; $d_c = 16$, $f_c = 2d_c = 32$.

\textbf{WH-TR~(t).} One encoder layer (width $d_t = 2C$, feed-forward width $f_t = 4d_t$) attends over the full sequence on the flattened $2C$-dim feature, i.e.\ Eq.~\ref{eq:flops_tf_layer} with $n{=}1$ sequence of length $S{=}T$:
\begin{equation}
\begin{aligned}F_{\mathrm{ttr}}(T, C) &= F_{\mathrm{TF}}(1, T, d_t, f_t) \\ &= T\,\big(8d_t^2 + 4 T d_t + 4 d_t f_t\big),\end{aligned}
\end{equation}
which is $\mathcal{O}(T^2)$, the only super-linear term among the models considered (visible as the rising WH-TR~(t)/(ct)/TR~(ct) curves in Figure~\ref{fig:flops_combined}(a)).\footnote{The local implementation windows this attention at 512 samples purely to fit training on our hardware, splitting $T>512$ into independent chunks; this turns the cost linear in $T$ beyond the window, but is an artifact of that hardware constraint rather than part of the model as defined, so we report the unwindowed $F_{\mathrm{ttr}}$ above.}

\textbf{WH-TR~(ct)} applies both cores in sequence: $F_{\mathrm{filt}} + F_{\mathrm{ctr}} + F_{\mathrm{ttr}}$. The standalone \textbf{TR~(ct)} baseline is $F_{\mathrm{ctr}} + F_{\mathrm{ttr}}$, without filters.

\subsection{Full-model totals}
Table~\ref{tab:flops_summary} collects the resulting FLOPs $F(T,C)$ for every model.

\begin{table}[t]
\centering
\caption{Total FLOPs per forward pass, $F(T,C)$, for one sequence ($B{=}1$). $F_{\mathrm{filt}}$ per Eq.~\ref{eq:flops_filters}; core terms as derived in \S\ref{sec:flops_cores}.}
\label{tab:flops_summary}
\small
\setlength{\tabcolsep}{4pt}
\begin{tabularx}{\columnwidth}{@{}lX@{}}
\toprule
\textbf{Model} & \textbf{FLOPs} $F(T,C)$ \\
\midrule
RNN & $F_{\mathrm{gru}}$ \\
TR (ct) & $F_{\mathrm{ctr}} + F_{\mathrm{ttr}}$ \\
WH-Poly & $F_{\mathrm{filt}} + F_{\mathrm{poly}}$ \\
WH-1D & $F_{\mathrm{filt}} + F_{\mathrm{1D}}$ \\
WH-2D & $F_{\mathrm{filt}} + F_{\mathrm{2D}}$ \\
WH-RNN & $F_{\mathrm{filt}} + F_{\mathrm{gru}}$ \\
WH-TR(c) & $F_{\mathrm{filt}} + F_{\mathrm{ctr}}$ \\
WH-TR(t) & $F_{\mathrm{filt}} + F_{\mathrm{ttr}}$ \\
WH-TR(ct) & $F_{\mathrm{filt}} + F_{\mathrm{ctr}} + F_{\mathrm{ttr}}$ \\
\bottomrule
\end{tabularx}
\end{table}

\subsection{Batch size and input length}
\label{sec:flops_batch}
$F_{\mathrm{filt}}$, $F_{\mathrm{poly}}$, $F_{\mathrm{1D}}$, $F_{\mathrm{2D}}$, $F_{\mathrm{gru}}$ and $F_{\mathrm{ctr}}$ are all linear in $T$ at fixed $C$, and the underlying computation depends only on the total number of processed samples: batching $B$ sequences of length $T$ costs the same $B \times F(T, C)$ as one sequence of length $BT$, so batch size and input length are interchangeable for every core except the temporal-attention one. $F_{\mathrm{ttr}}$ is quadratic in $T$ but only linear in $B$ (it attends within each sequence independently, never across the batch), so batch size and input length are never interchangeable for WH-TR~(t)/(ct) or the TR~(ct) baseline, regardless of $T$.

\subsection{FLOPs vs.\ input length}
Figure~\ref{fig:flops_combined}(a) plots $F(T,C)/T$ against $T$ for $C=4$, using the models and hyperparameters above; panel (b) shows the complementary scaling in $C$ at fixed $T=512$.

\section{Extra Results}
\label{sec:det_results}
\begin{figure*}[t]
    \centering
    \includegraphics[width=\linewidth]{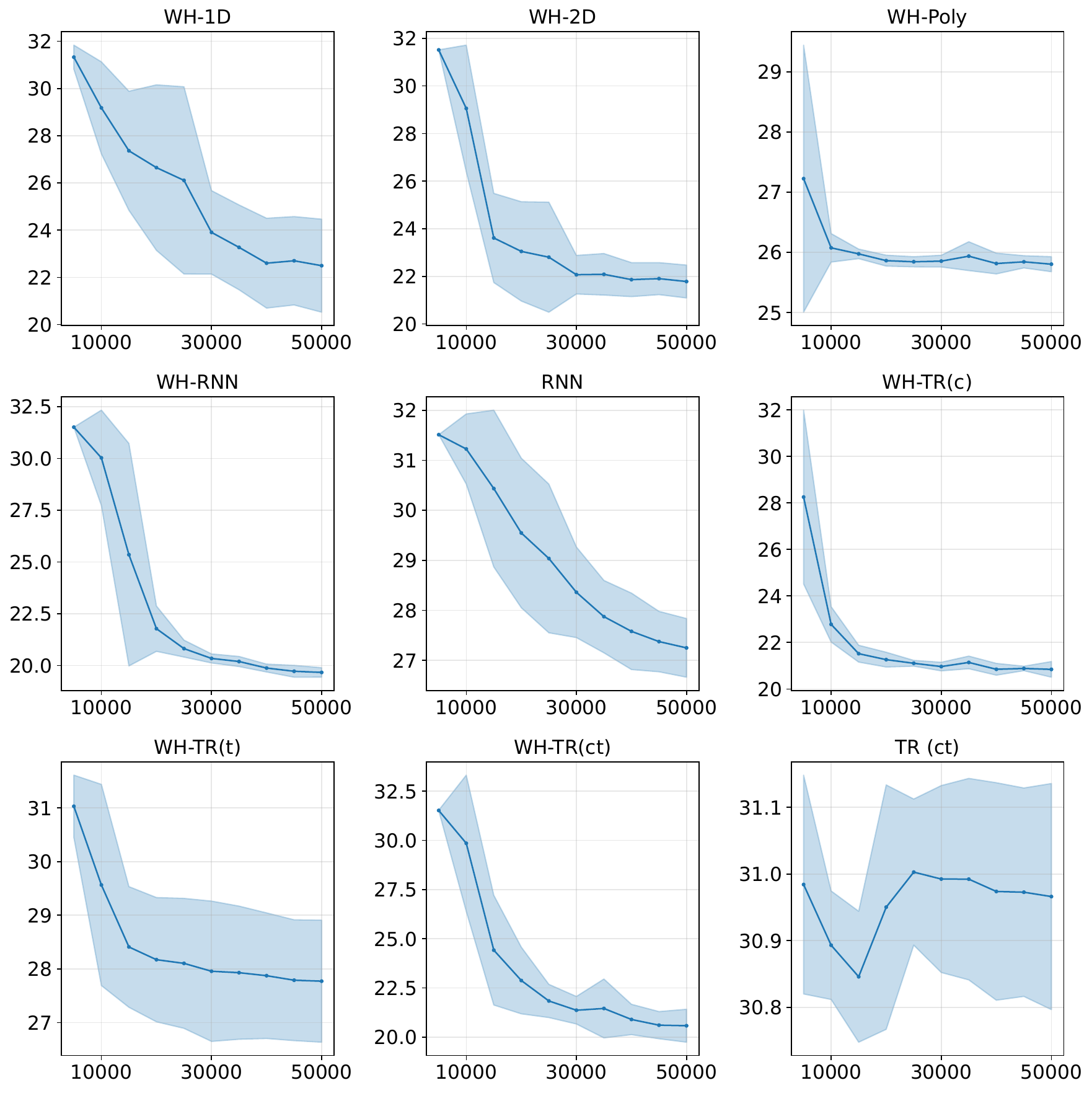}
    \caption{Per-model convergence on \texttt{2TR}: mean $P^{\mathrm{res}}$ over $5$ random seeds with a shaded $95\%$ confidence interval.}
    \label{fig:conv-2tr}
  \end{figure*}

\begin{figure*}[t]
    \centering
    \includegraphics[width=\linewidth]{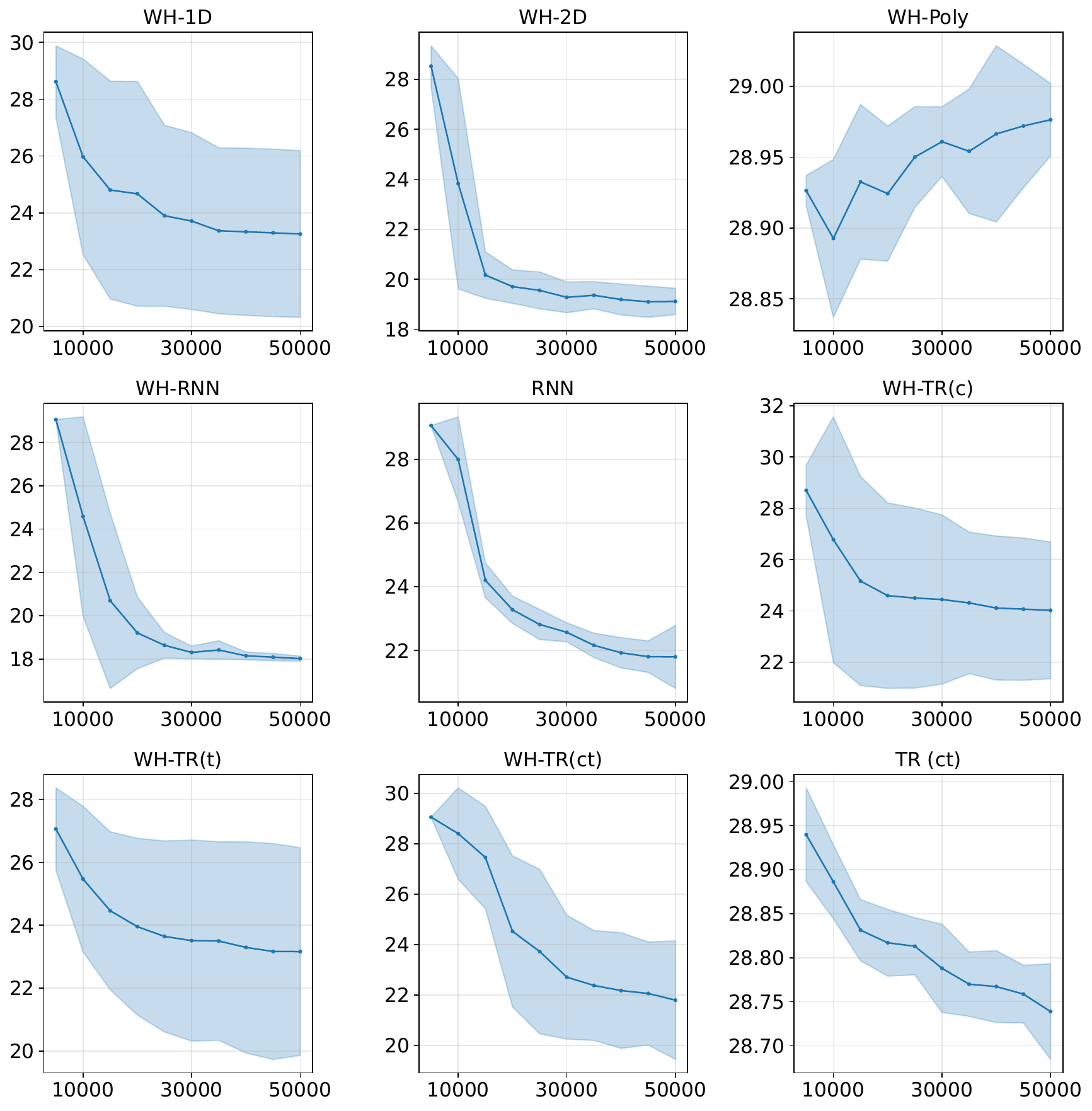}
    \caption{Per-model convergence on \texttt{4TR1EXT}: mean $P^{\mathrm{res}}$ over $5$ random seeds with a shaded $95\%$ confidence interval.}
    \label{fig:conv-4tr1}
  \end{figure*}

\begin{figure*}[t]
    \centering
    \includegraphics[width=\linewidth]{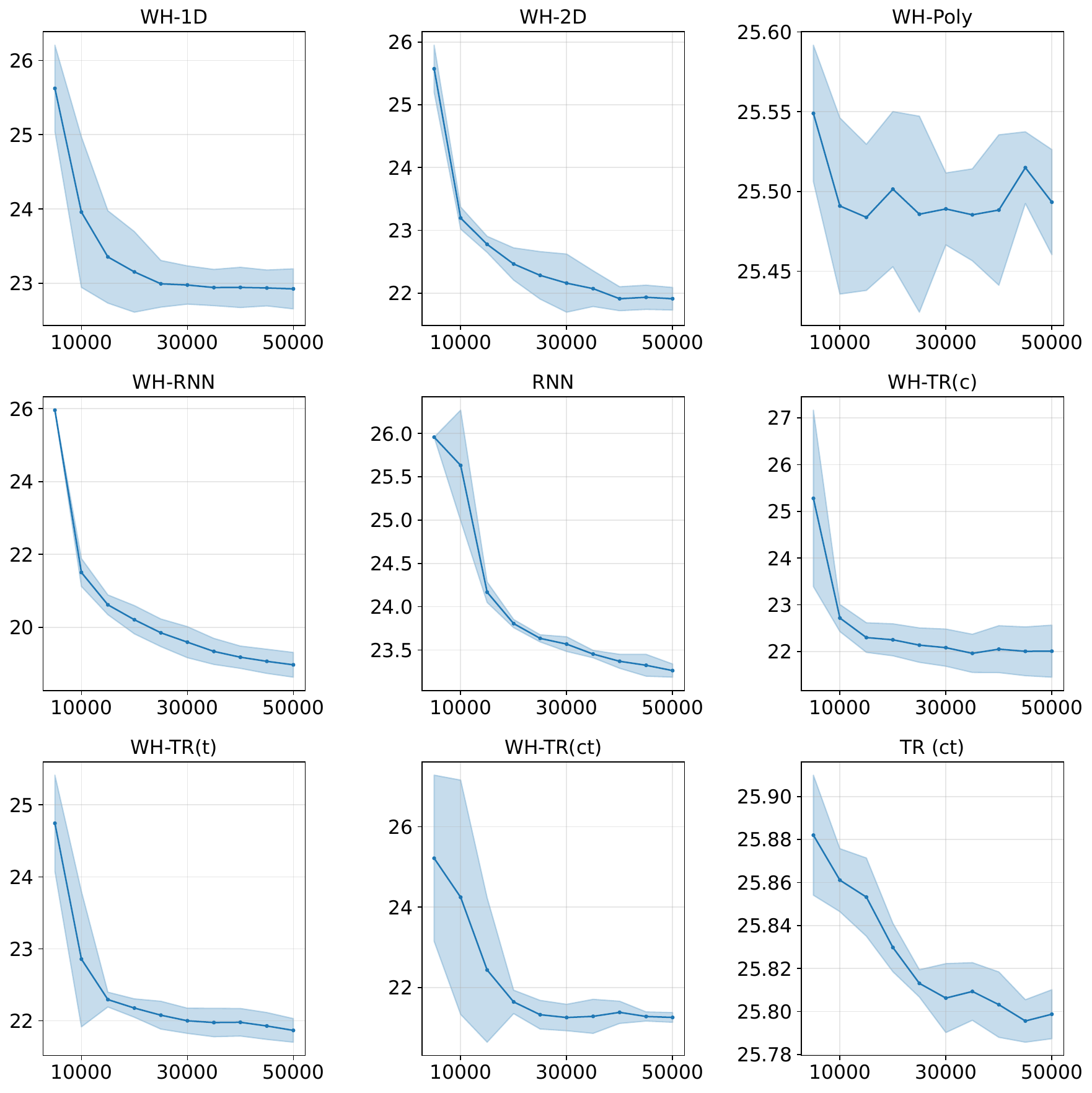}
    \caption{Per-model convergence on \texttt{4TR3EXT}: mean $P^{\mathrm{res}}$ over $5$ random seeds with a shaded $95\%$ confidence interval.}
    \label{fig:conv-4tr3}
  \end{figure*}

\begin{figure*}[t]
    \centering
    \includegraphics[width=\linewidth]{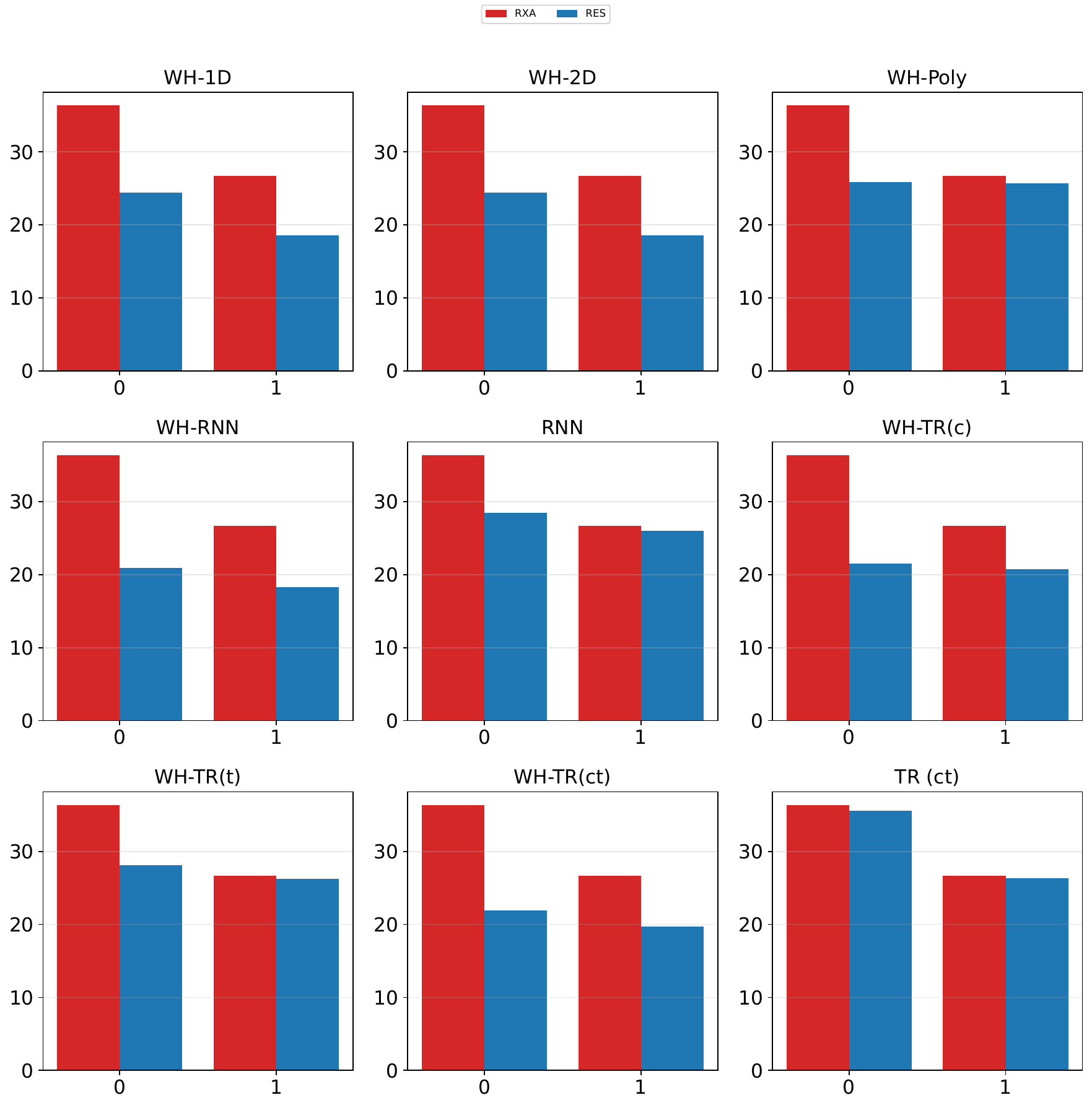}
    \caption{Per-channel levels on \texttt{2TR}: received power before
    cancellation (RXA, red) and residual power after cancellation
    (RES, blue) for each of the $2$ antennas, one panel per model.}
    \label{fig:bar-2tr}
  \end{figure*}

\begin{figure*}[t]
    \centering
    \includegraphics[width=\linewidth]{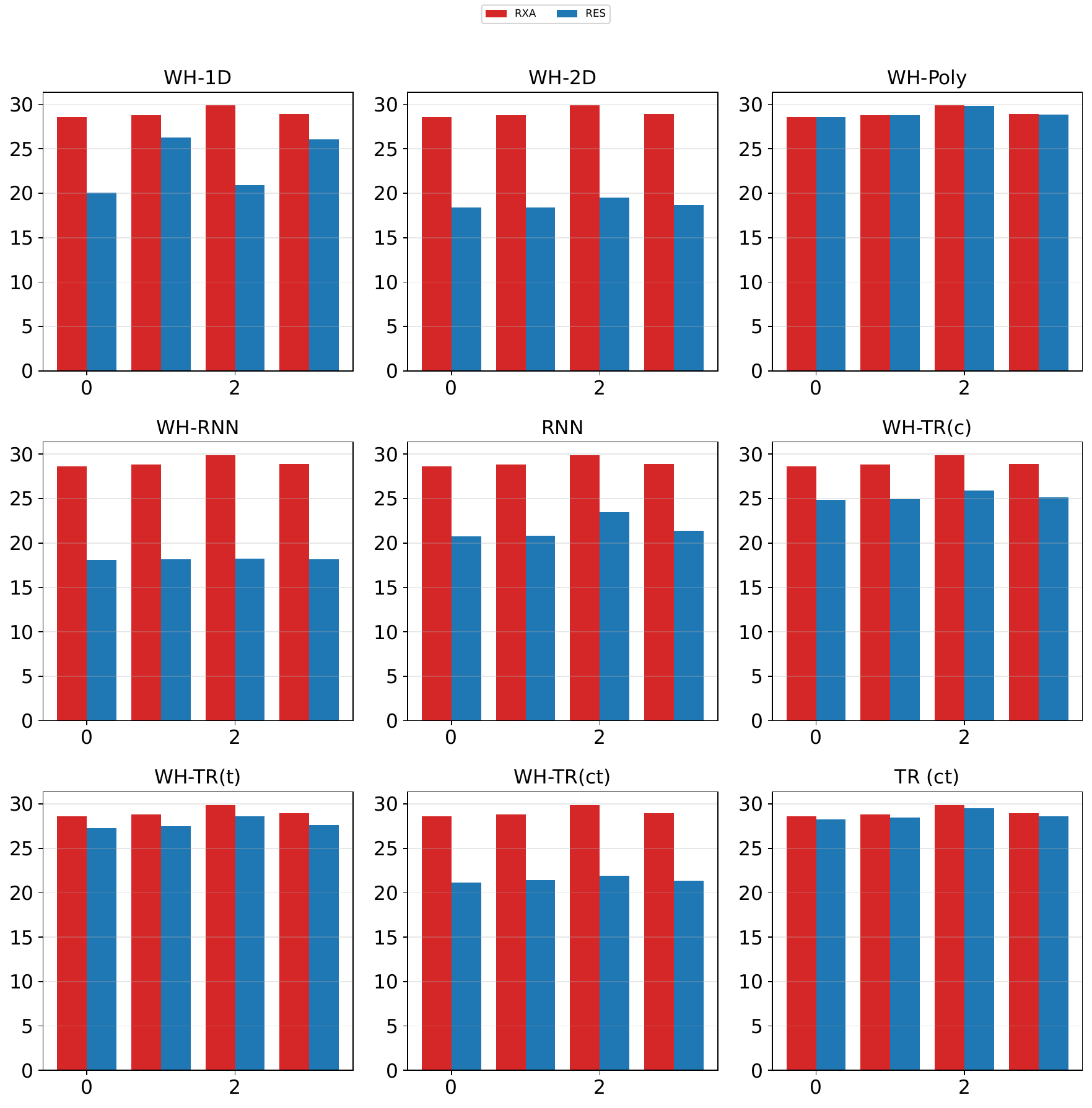}
    \caption{Per-channel levels on \texttt{4TR1EXT}: received power
    before cancellation (RXA, red) and residual power after
    cancellation (RES, blue) for each of the $4$ antennas, one panel
    per model.}
    \label{fig:bar-4tr1}
  \end{figure*}

\begin{figure*}[t]
    \centering
    \includegraphics[width=\linewidth]{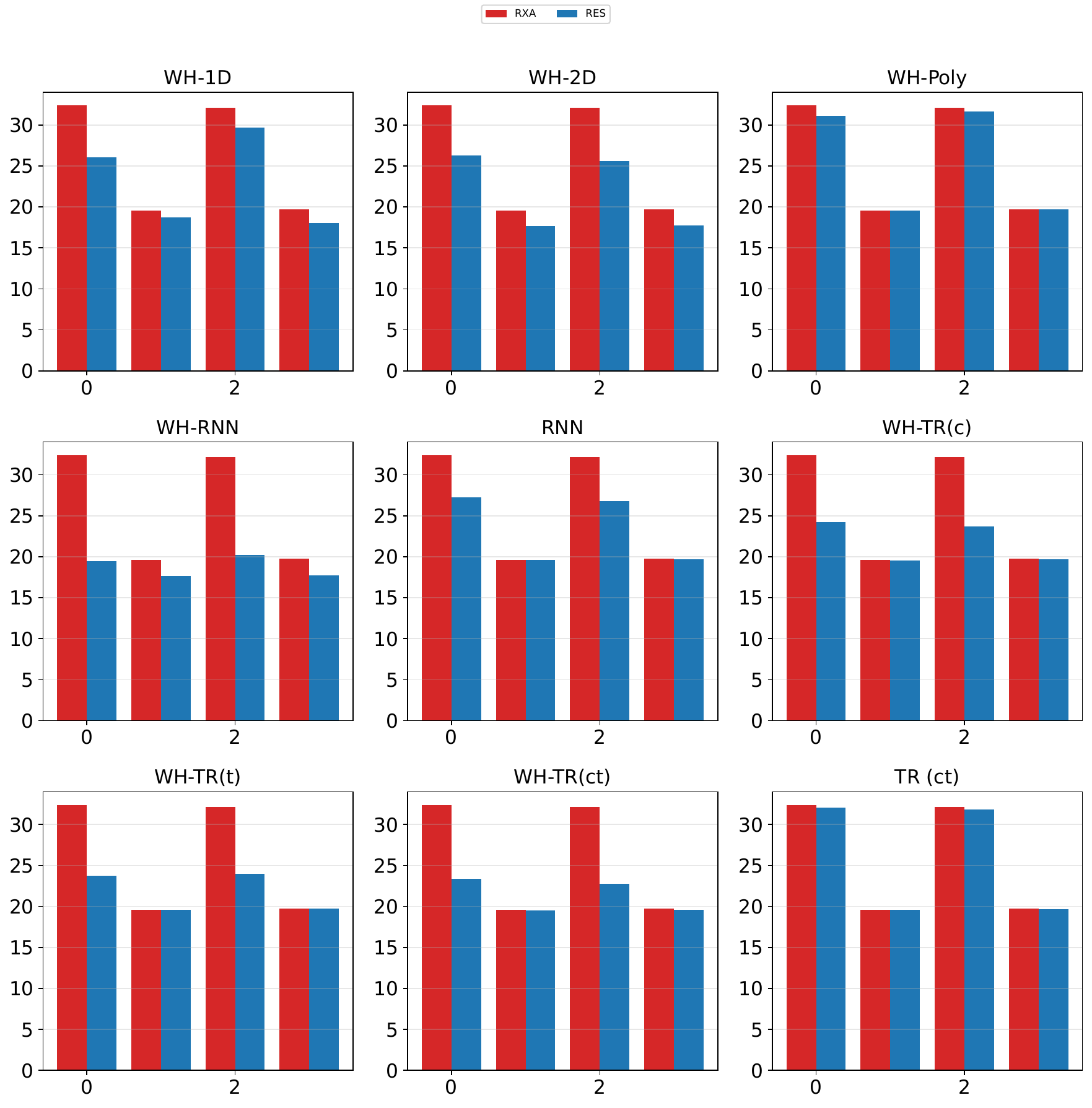}
    \caption{Per-channel levels on \texttt{4TR3EXT}: received power
    before cancellation (RXA, red) and residual power after
    cancellation (RES, blue) for each of the $4$ antennas, one panel
    per model.}
    \label{fig:bar-4tr3}
  \end{figure*}

\begin{figure*}[t]
    \centering
    \includegraphics[width=\linewidth]{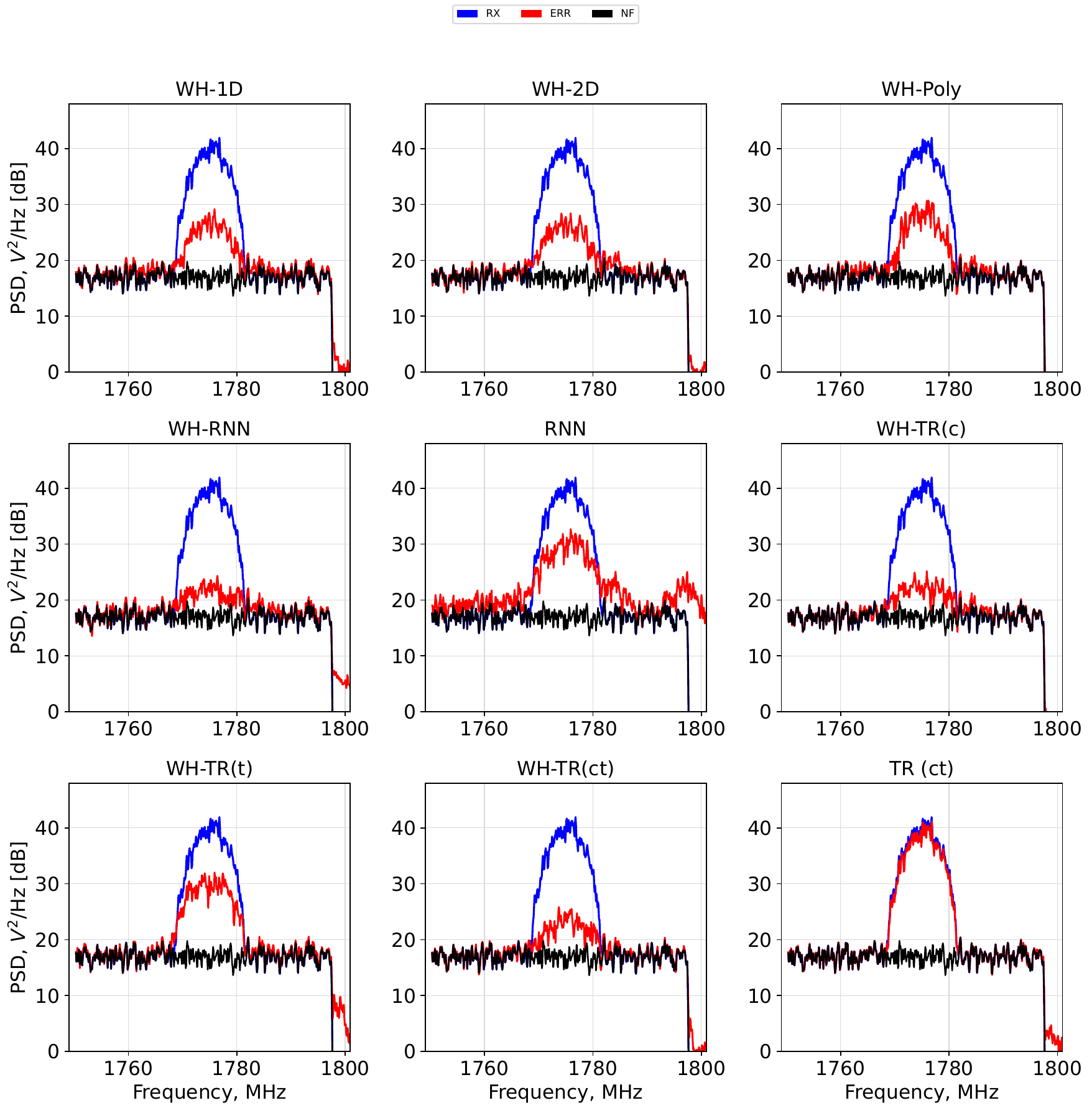}
    \caption{Channel-zero spectra on \texttt{2TR}. Power spectral density
    of the received signal (RX, blue), the residual error after
    cancellation (ERR, red), and the noise floor (NF, black), one
    panel per model. Models where ERR tracks NF closely (e.g.\
    WH-RNN) cancel the PIM hump almost completely; where ERR tracks RX
    instead (e.g.\ \texttt{TR~(ct)}), cancellation has essentially
    failed. Results of a single training run; $x$ axis: RF frequency in MHz, $y$ axis: power spectral density in dB.}
    \label{fig:spec-2tr}
  \end{figure*}

\begin{figure*}[t]
    \centering
    \includegraphics[width=\linewidth]{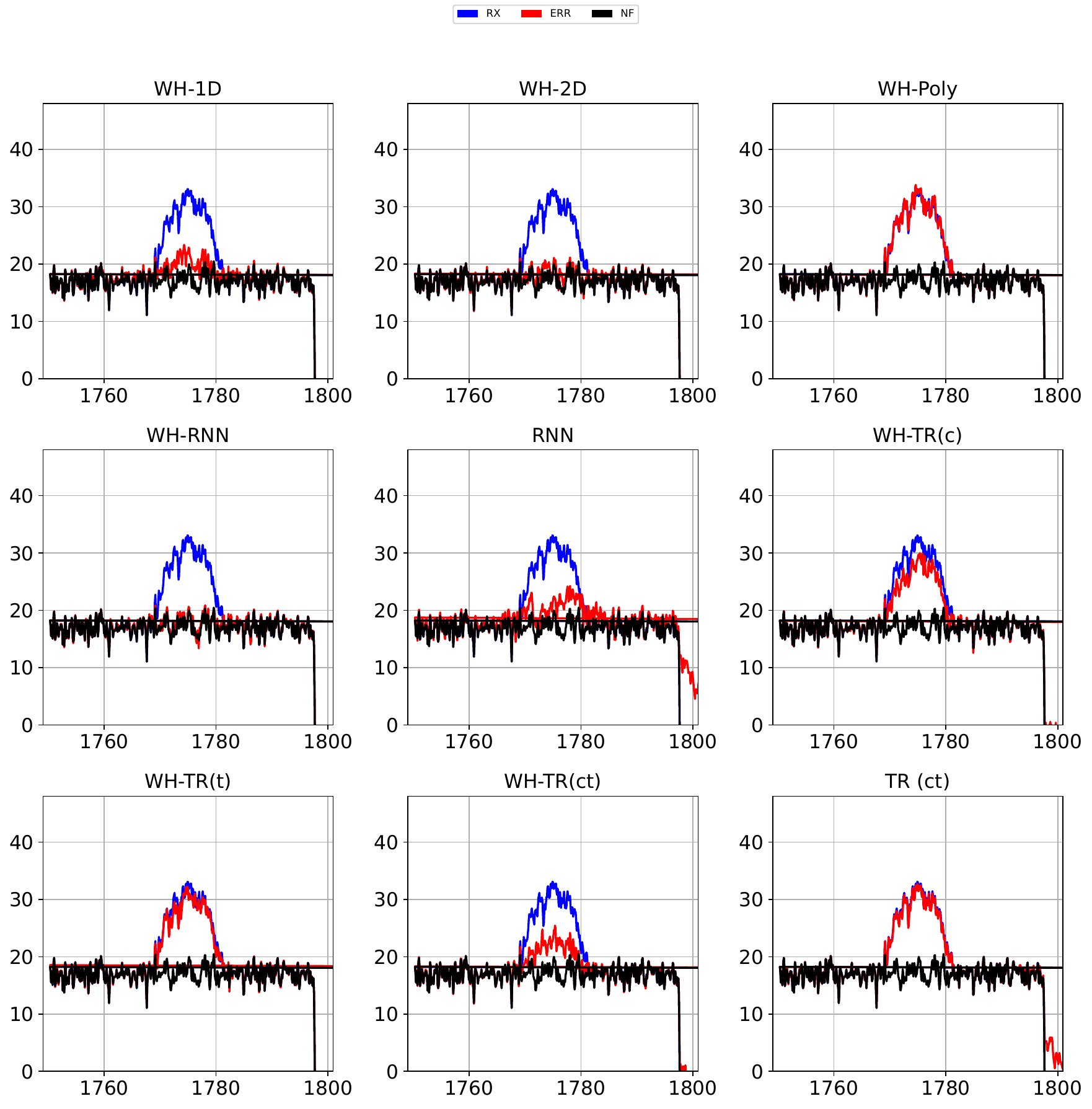}
    \caption{Channel-zero spectra on \texttt{4TR1EXT}. Power spectral
    density of the received signal (RX, blue), the residual error
    after cancellation (ERR, red), and the noise floor (NF, black),
    one panel per model. WH-RNN and WH-2D suppress the
    PIM hump most strongly; WH-Poly and
    \texttt{TR~(ct)} leave it largely uncancelled. Results of a single training run; axes as in Figure~\ref{fig:spec-2tr}.}
    \label{fig:spec-4tr1}
  \end{figure*}

\begin{figure*}[t]
    \centering
    \includegraphics[width=\linewidth]{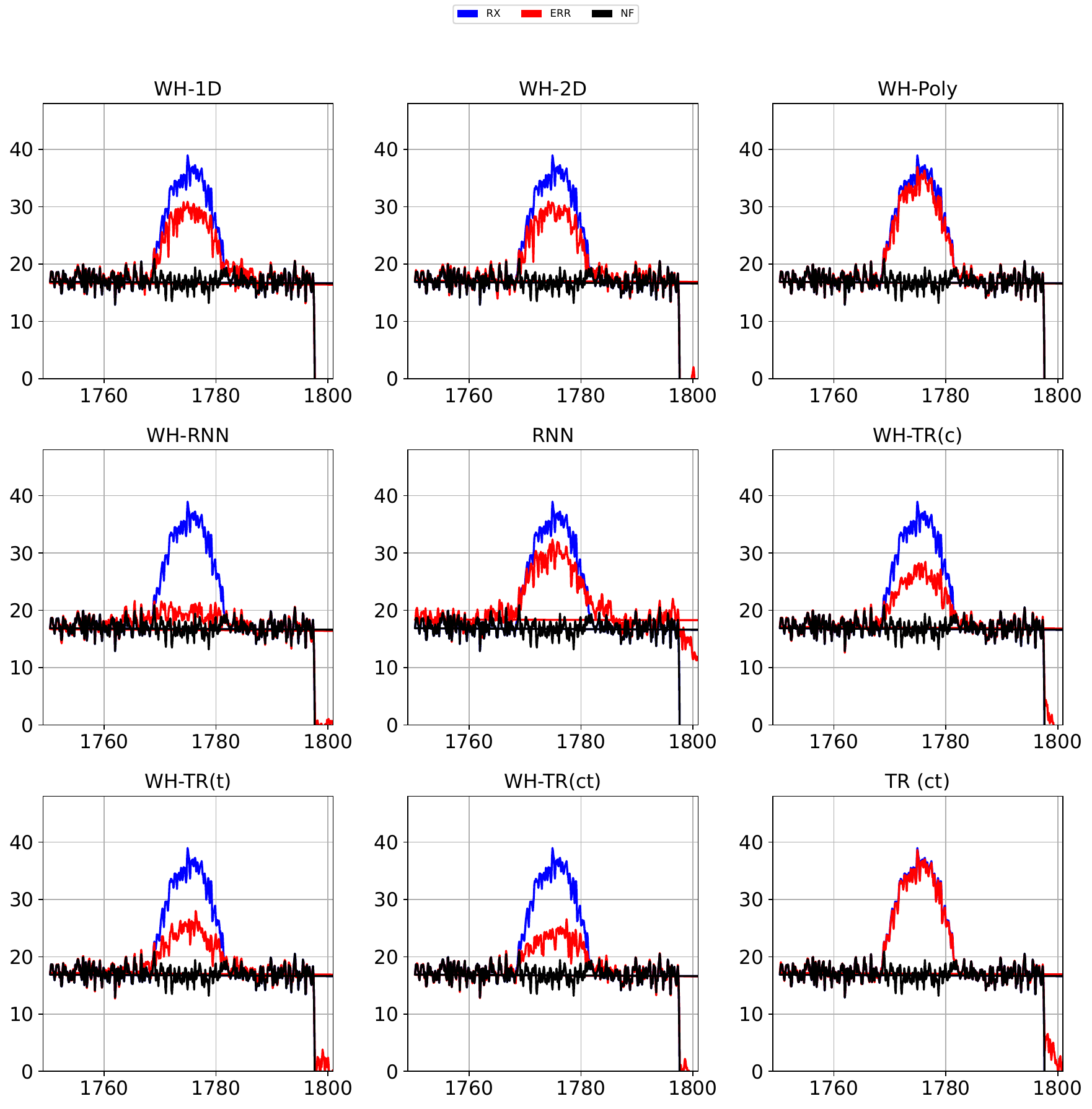}
    \caption{Channel-zero spectra on \texttt{4TR3EXT}. Power spectral
    density of the received signal (RX, blue), the residual error
    after cancellation (ERR, red), and the noise floor (NF, black),
    one panel per model. WH-RNN again suppresses the PIM hump most
    strongly; weaker cores leave a clear residual. Results of a single training run; axes as in Figure~\ref{fig:spec-2tr}.}
    \label{fig:spec-4tr3}
  \end{figure*}

This appendix complements \S\ref{sec:results} with per-model training curves with confidence intervals (Figures~\ref{fig:conv-2tr}--\ref{fig:conv-4tr3}), per-antenna residual levels (Figures~\ref{fig:bar-2tr}--\ref{fig:bar-4tr3}) and channel-zero spectra (Figures~\ref{fig:spec-2tr}--\ref{fig:spec-4tr3}).




\subsection{Per-model convergence with confidence levels}
Figures~\ref{fig:conv-2tr}--\ref{fig:conv-4tr3} complement the main text with a $3\times 3$ grid of per-model training curves.
Each panel shows the multi-seed mean against iteration (up to
$5\cdot 10^{4}$) and a shaded $95\%$ Student-$t$ range over $5$ random seeds.
The behavior of the means is already discussed in the
main body, so we focus here on what the intervals show us about stability.

On \texttt{2TR} (Fig.~\ref{fig:conv-2tr}), WH-RNN and the stronger WH
cores (WH-TR~(ct), WH-TR~(c), WH-2D, WH-1D) descend with a narrow band
that shrinks as training proceeds.
Standalone TR~(ct) stays flat near the initial level with almost no seed
spread: the Transformer core without the TX/RX FIR stages simply does not
learn cancellation.
WH-Poly and the standalone RNN improve more slowly; their bands remain
wider mid-training but settle once the curves plateau.

On both four-channel datasets, WH-RNN has the lowest mean residual
power (Figs.~\ref{fig:conv-4tr1}--\ref{fig:conv-4tr3}).
The uncertainty in the WH-TR~(ct) result differs substantially between
configurations. Its mean residual power is $21.80\pm2.35$\,dB on
\texttt{4TR1EXT} and $21.26\pm0.12$\,dB on \texttt{4TR3EXT}
(Table~\ref{tab:tmp_results}). WH-Poly and TR~(ct) achieve less
than $0.5$\,dB of mean cancellation on either 4TR dataset.
Each panel has its own vertical scale. Compare changes in dB using the tick labels, since even small changes in the residual of \texttt{TR~(ct)} can appear large.

\subsection{Per-channel spectral power levels}
\label{sec:app-barplot-mosaics}

Figures~\ref{fig:bar-2tr}--\ref{fig:bar-4tr3} break the scalar
$P^{\mathrm{res}}$ of Table~\ref{tab:tmp_results} into per-antenna
receive (RXA) and residual (RES).
The question is
whether cancellation is uniform across channels or concentrated on a
few antennas.

On \texttt{2TR} (Fig.~\ref{fig:bar-2tr}), strong WH models lower RES on
both channels together.
Failures such as TR~(ct) leave RES close to RXA on every antenna, so
the poor performance in the main table is not hidden by averaging.
On \texttt{4TR1EXT} (Fig.~\ref{fig:bar-4tr1}), WH-RNN and WH-2D keep a
clear RXA--RES gap across the four antennas, while weaker cores track
RXA more closely.
\texttt{4TR3EXT} (Fig.~\ref{fig:bar-4tr3}) shows the same pattern:
WH-RNN maintains the most consistent separation, whereas WH-Poly and
TR~(ct) stay near the RXA height.

\subsection{Channel-zero spectra}
Figures~\ref{fig:spec-2tr}--\ref{fig:spec-4tr3} illustrate individual
runs on receive channel zero. On the four-channel datasets the residual
spectra of WH-Poly and TR~(ct) closely follow the received spectra.
WH-RNN reduces the in-band PIM peak in both configurations.
The aggregate results in Table~\ref{tab:tmp_results} cover all
receive channels and five seeds.
\end{document}